\documentclass{article}

\usepackage{microtype}
\usepackage{graphicx}
\usepackage{booktabs}
\usepackage{amsmath,amssymb,amsthm,mathtools}
\usepackage{enumitem}
\usepackage{placeins}
\setlist[itemize]{leftmargin=1.2em, itemsep=2pt, parsep=0pt, topsep=2pt, partopsep=0pt}
\setlist[enumerate]{leftmargin=1.4em, itemsep=2pt, parsep=0pt, topsep=2pt, partopsep=0pt}
\usepackage{hyperref}

\usepackage[preprint]{icml2026}
\theoremstyle{plain}
\newtheorem{theorem}{Theorem}
\newtheorem{proposition}{Proposition}
\newtheorem{lemma}{Lemma}
\newtheorem{corollary}{Corollary}
\theoremstyle{definition}

\theoremstyle{remark}

\icmltitlerunning{When Looping Breaks Benign Overfitting: Spectral Sharpening and Statistical Overthinking}

\begin{document}

\twocolumn[
\icmltitle{When Looping Breaks Benign Overfitting:\\
Spectral Sharpening and Statistical Overthinking in Looped Transformers}

\icmlsetsymbol{equal}{*}

\begin{icmlauthorlist}
\icmlauthor{Haonan Xiao}{isu}
\icmlauthor{Chunlin Li}{uva}
\end{icmlauthorlist}

\icmlaffiliation{isu}{Iowa State University}
\icmlaffiliation{uva}{University of Virginia}

\icmlcorrespondingauthor{Chunlin Li}{chunlin@virginia.edu}

\icmlkeywords{Looped Transformers, In-Context Learning, Benign Overfitting, Double Descent, Spectral Sharpening}

\vskip 0.3in
]

\printAffiliationsAndNotice{}

\begin{abstract}
Looped transformers reuse a single weight-tied block across loops, and running extra loops at test time often degrades accuracy beyond the trained depth, a failure usually blamed on unstable recurrent dynamics.
We identify a distinct statistical cause: short multi-loop training breaks benign overfitting, so even a stable looped model \emph{overthinks} as test depth grows.
In looped linear in-context regression, we prove that one training loop preserves the spectral tail of the data, whereas multi-loop training introduces a first-order shared-Gram penalty on weak tail directions, an effect we call \emph{spectral sharpening}, before deeper training can reverse this pressure.
When tail pruning strips away the spectral tail needed to absorb noise, extra test loops remove test-time implicit regularization and push the predictor toward a harmful interpolator near the double-descent peak.
On a two-level spectrum, two-loop training admits a strict local minimum with zero tail weights whose limiting risk diverges at the interpolation threshold, while the one-loop optimum induces effective ridge regularization with uniformly bounded risk at fixed context length.
Restoring only the pruned tail in linear models cuts limiting risk by 57\%. Across nonlinear softmax Transformers, real-data classification, and Ouro-1.4B, paired variance decomposition shows that context-label sensitivity quantitatively tracks label-noise variance, separating bounded-state overthinking from collapse and providing a stopping signal without query labels.
\end{abstract}

\section{Introduction}
\label{sec:intro}

\begin{figure*}[t]
\centering
\includegraphics[width=0.74\textwidth]{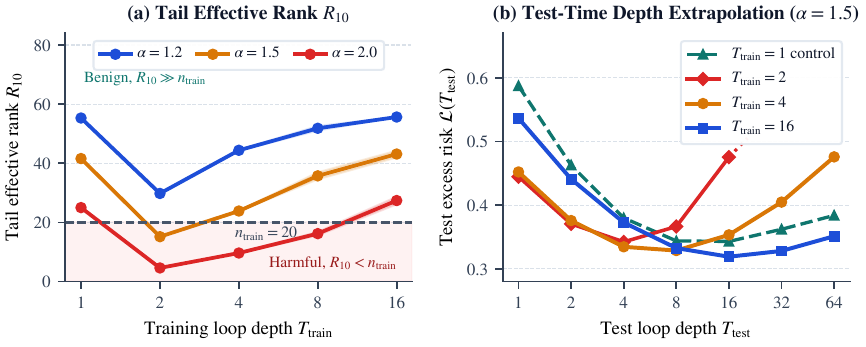}
\caption{\textbf{Short multi-loop training sharpens the learned preconditioner spectrum and raises excess risk at large test depths.}
Linear looped in-context regression with unconstrained diagonal $P$ at $d=100$, $\lambda_j=j^{-\alpha}$, and $n_{\mathrm{train}}=n_{\mathrm{test}}=20$, averaged over 5 seeds.
(a)~Tail effective rank $R_{10}(P_+\Sigma)$ of the positive part $P_+=\max(P,0)$ versus $T_{\mathrm{train}}$; the dashed line marks $n_{\mathrm{train}}=20$. Short multi-loop training reduces tail rank before $T_{\mathrm{train}}=16$ restores it.
(b)~Excess risk $\mathcal{L}(T_{\mathrm{test}})$ at $\alpha=1.5$ for $T_{\mathrm{train}}\in\{2,4,16\}$ and the scaled one-loop optimum $0.5\,P^{\ast}(1)$; $T_{\mathrm{train}}=2$ exceeds the plotted range past $T_{\mathrm{test}}=16$.}
\label{fig:spectral-sharpening}
\end{figure*}

Looped transformers apply one weight-tied block repeatedly, trading parameters for depth \citep{dehghani2019universal,giannou2023looped,yang2024looped,saunshi2025reasoning}.
Running extra loops at test time is now a standard way to scale inference compute, both in models trained with randomized depth \citep{geiping2025scaling} and in models trained to a fixed loop count \citep{zhu2025scaling}.
The premise is that each extra loop refines the answer.
In practice, accuracy often drops beyond the trained loop count. For example, Ouro-2.6B-Thinking falls from 50.30 on AIME 2025 at $T_{\mathrm{test}}=4$ to 24.33 at $T_{\mathrm{test}}=8$ \citep{zhu2025scaling}, and fixed-depth recurrent transformers show similar test-time logit-margin decay in implicit multi-hop reasoning, mitigated by dynamic recurrence \citep{kohli2026loop}.

Existing explanations are dynamical. Recurrent networks ``overthink'' when repeated looping drifts away from a useful state \citep{bansal2022endtoend}, and the stability of the fixed point governs generalization \citep{labovich2026stability}.
Statistical theory points to a different failure that survives even when the test-time loop is stable.
In-context linear regression provides the cleanest testbed, where each forward loop at test time runs one step of preconditioned gradient descent on the prompt's context $(X,y)$ with the learned weights frozen \citep{vonoswald2023transformers,ahn2023transformers,yang2024looped,gatmiry2024can}.
Stopping those test-time loops early carries implicit ridge regularization \citep{ali2019continuous}, whereas running extra test loops removes that regularization and yields an unregularized interpolator.
By benign-overfitting theory, interpolation remains harmless only when the spectral tail of the preconditioned covariance has effective rank well above the context length \citep{bartlett2020benign,amari2021when,mallinar2022benign,tsigler2023benign,frei2025trained}.
How multi-loop training reshapes that spectral tail, and how extra test loops then interact with residual and label noise, remains unexamined.

We show that extra test-time loops degrade generalization even when the test-time loop is stable, a failure we call \emph{statistical overthinking}.
Under weight sharing, training depth acts as an algorithmic inductive bias. Short-loop training prunes the spectral tail and pushes the limiting interpolator across the benign-overfitting boundary.
The pruning comes from two competing roles played by any weak tail direction.
Its signal reward scales quadratically with its variance, while its step-size interference with leading high-variance directions through the shared Gram matrix scales linearly with its variance.
After one training loop only the quadratic signal term enters the loss, so the optimal preconditioner preserves the tail.
From two loops onward, the linear interference dominates in the tail, driving tail weights toward zero or negative values in an effect we call \emph{spectral sharpening}.
Once the tail effective rank falls below the context length, extra test loops approach the double-descent peak \citep{belkin2019reconciling,hastie2022surprises}, inflating both the residual variance of the pruned tail and any test-time label noise.
At larger training depths this pruning pressure reverses, restoring the spectral tail and benign extrapolation (Fig.~\ref{fig:spectral-sharpening}).

This phenomenon extends beyond linear attention.
In nonlinear softmax Transformers, real-data in-context classification, and the open-weight looped language model Ouro-1.4B, fixed short-loop training reproduces bounded-state test-time degradation.
Sensitivity to context labels separates statistical overthinking from input-forgetting collapse, because collapse drives this sensitivity toward zero while statistical overthinking inflates it, providing a diagnostic test-time stopping signal without query labels.

Our main contributions are:
\begin{itemize}[leftmargin=1.1em, itemsep=2pt, parsep=0pt, topsep=3pt, partopsep=0pt]
\item We derive the tail loss gradient for every training depth, prove that small-step multi-loop training ($T_{\mathrm{train}}\ge 2$) penalizes weak tail directions at first order before deeper loops reverse the sign, and construct a two-loop local minimum whose limiting risk diverges at the interpolation threshold while the one-loop optimum stays bounded.
\item We link tail pruning to double-descent inflation under extra test loops, show how it interacts with context length and tested step-size decay schedules, and extend the analysis to full-matrix linear attention.
\item We show via paired variance decomposition in softmax Transformers that context-label sensitivity tracks label-noise variance, supports query-label-free early stopping in real-data classification, and rises alongside bounded-state accuracy loss in Ouro-1.4B.
\end{itemize}

\section{Setup and Training Regimes}
\label{sec:setup}

\paragraph{Data.}
A prompt holds $n$ context pairs $(x_i,y_i)$ and a query $x_q$, with $x\sim\mathcal{N}(0,\Sigma)$ in $\mathbb{R}^d$ and $d>n_{\mathrm{train}}$.
The covariance $\Sigma=\mathrm{diag}(\lambda_1,\dots,\lambda_d)$ has spectrum $\lambda_j=j^{-\alpha}$ with $\alpha>1$, and $\tau=\operatorname{tr}\Sigma$.
Labels are $y=X\beta+\varepsilon$, where $X\in\mathbb{R}^{n\times d}$ stacks $x_1^\top,\dots,x_n^\top$, $\beta\sim\mathcal{N}(0,\sigma_\beta^2 I_d)$ is drawn afresh per prompt, and $\varepsilon\sim\mathcal{N}(0,\sigma^2 I_n)$; we write $\nu=\sigma^2/\sigma_\beta^2$.
Our default simulations use $d=100$, $\sigma=0.5$, and $\sigma_\beta^2=1/\tau$, so $\mathbb{E}[(x^\top\beta)^2]=1$.
The context length is $n_{\mathrm{train}}$ in training and $n_{\mathrm{test}}$ at evaluation; we write $n$ when $n_{\mathrm{train}}=n_{\mathrm{test}}$ or when a statement applies to both. Likewise, the loop depth is $T_{\mathrm{train}}$ in training and $T_{\mathrm{test}}$ at evaluation, and $T$ denotes a generic forward-pass depth.

\paragraph{Looped model.}
In each forward pass, a looped linear self-attention layer applies its learned preconditioner $P$ for $T$ steps of in-context preconditioned gradient descent on $(X,y)$ \citep{ahn2023transformers,mahankali2024one,gatmiry2024can}.
We start with a diagonal preconditioner $P=\mathrm{diag}(p_1,\dots,p_d)$ shared across loops, which aligns $P$ with the eigenbasis of $\Sigma$ and isolates how looping reshapes each spectral direction; Sec.~\ref{sec:attention} relaxes $P$ to a full matrix.
Starting from $\hat\beta_0=0$, the model runs $T$ steps and predicts $\hat y_q=x_q^\top\hat\beta_T$:
\begin{equation}
\hat\beta_{t+1}=\hat\beta_t+\tfrac1n PX^\top(y-X\hat\beta_t), \qquad t=0,\dots,T-1.
\label{eq:loop}
\end{equation}
In closed form, $\hat\beta_T=\tfrac1n PX^\top S_T(K)y$ with $S_T(K)=\sum_{t=0}^{T-1}(I-K)^t$ and $K=\tfrac1n XPX^\top$.
For $P\ge 0$, on the contraction event $\{\lambda_{\max}(K)<2\}$, $\hat\beta_T$ converges to $\hat\beta_\infty=PX^\top(XPX^\top)^{+}y$.
With $k$ positive entries in $P$, $\hat\beta_\infty$ is ordinary least squares on those $k$ coordinates if $k<n$, and the $P^{-1}$-weighted minimum-norm interpolator on the active coordinates if $k\ge n$ \citep{amari2021when}, with no implicit ridge in either case.

\paragraph{Metrics.}
The population excess risk after $T$ loops is
\begin{equation}
\mathcal{L}_T(P)=\mathbb{E}_X[\ell_T(P;X)]=\mathbb{E}\,\bigl\|\Sigma^{1/2}(\hat\beta_T-\beta)\bigr\|_2^2,
\label{eq:risk}
\end{equation}
where $\ell_T(P;X)=\mathbb{E}_{\beta,\varepsilon}[\lVert\Sigma^{1/2}(\hat\beta_T-\beta)\rVert_2^2\mid X]$ is the conditional risk given $X$, excluding irreducible noise $\sigma^2$. We write $\mathcal{L}_\infty(P)$ for the risk of the algebraic limit estimator $\hat\beta_\infty$; rare noncontractive draws can separate it from $\lim_{T\to\infty}\mathcal{L}_T(P)$.
The \emph{best-depth risk} is $\min_{T_{\mathrm{test}}}\mathcal{L}_{T_{\mathrm{test}}}(P)$.
For a covariance with eigenvalues $\mu_1\ge\mu_2\ge\cdots$, \citet{bartlett2020benign} define the two tail effective ranks $r_k=(\sum_{i>k}\mu_i)/\mu_{k+1}$ and $R_k=(\sum_{i>k}\mu_i)^2/\sum_{i>k}\mu_i^2$.
Unconstrained training can push tail entries of $P$ negative, flipping step signs and destabilizing deep loops; imposing $P\ge 0$ rules out that instability.
With $P_+=\max(P,0)$, we track $R_{10}$ on $P_+\Sigma$ as a fixed-cutoff tail diagnostic beyond the top 10 modes, where $\lambda_{10}\approx 0.03$ at $\alpha=1.5$, alongside Bartlett's critical index $k^\star=\min\{k:r_k\ge n\}$.
A small $R_{10}$ relative to $n$ and the absence of a finite $k^\star$ indicate that the tail can no longer absorb noise harmlessly.

\paragraph{Three training regimes.}
All three regimes share Eq.~\eqref{eq:loop}:
(i)~\emph{fixed-depth looped} models train one shared $P$ to minimize $\mathcal{L}_{T_{\mathrm{train}}}(P)$, either unconstrained or with $P\ge 0$;
(ii)~\emph{randomized-depth looped} models minimize $\mathbb{E}_{T\sim\mathrm{Unif}[1,T_{\max}]}\,\mathcal{L}_T(P)$ with $T_{\max}=16$; and
(iii)~\emph{unlooped $L$-layer} models train independent $P_1,\dots,P_L$ via $\hat\beta_{t+1}=\hat\beta_t+\tfrac1n P_{t+1}X^\top(y-X\hat\beta_t)$ and are evaluated at depth $L$.
We train each objective with Adam on the exact conditional risk $\ell_T(P;X)$ over fresh draws of $X$.

\section{Spectral Sharpening and Statistical Overthinking}
\label{sec:theory}

\subsection{Spectral Sharpening}
\label{sec:sharpening}

To understand why training depth reshapes the preconditioner, we examine the first-order gradient $\partial_{p_j}\mathcal{L}_T(P)\vert_{p_j=0}$ of a single tail coordinate $p_j$ with the remaining coordinates $P_{-j}$ held fixed.
A negative derivative means the objective rewards fitting direction $j$, whereas a positive derivative drives $p_j$ toward zero or negative values.

\begin{proposition}[One loop preserves the tail]
\label{prop:one-loop}
For $T_{\mathrm{train}}=1$ and $n=n_{\mathrm{train}}$, $\mathcal{L}_1(P)$ is separable and strictly convex in $(p_1,\dots,p_d)$, with unique minimizer
\begin{equation}
p_j^{\ast}(1)=\frac{n}{(n+1)\lambda_j+\tau+\nu}>0,
\label{eq:p1}
\end{equation}
which increases in $j$. Its first-order derivative at $p_j=0$ equals $-2\sigma_\beta^2\lambda_j^2<0$ for every $P_{-j}$.
\end{proposition}

With a single step, each coordinate reads out its own signal without interacting with other directions.
Eq.~\eqref{eq:p1} recovers the one-step linear attention optimum \citep{ahn2023transformers,mahankali2024one}, dampening the head through $(n+1)\lambda_j$ while lifting the tail toward the positive plateau $n/(\tau+\nu)$ and preserving a high tail effective rank ($R_{10}=42.1>n_{\mathrm{train}}=20$ at $\alpha=1.5$).
As soon as the model loops twice, however, the shared Gram matrix $K=\tfrac1n XPX^\top$ couples every coordinate into every other coordinate's effective step size.

\begin{theorem}[First-order tail gradient, general $T$]
\label{thm:margin}
Let $T\ge2$ be an integer, let $P_{-j}\in\mathbb{R}^{d-1}$ be arbitrary, and set $p_j=0$. Then
\begin{equation}
\begin{split}
\frac{\partial\mathcal{L}_T}{\partial p_j}\bigg\vert_{p_j=0}
&=\lambda_j\,C_1^{(T)}(P_{-j})\\
&\quad-\lambda_j^{2}\,C_2^{(T)}(P_{-j}),
\end{split}
\label{eq:margin}
\end{equation}
where $C_1^{(T)}$ and $C_2^{(T)}$ are explicit Gaussian expectations over the other columns of $X$ that do not depend on $\lambda_j$ (Appendix~\ref{app:proofs}).
\end{theorem}

\emph{Proof sketch.}
Because $\Sigma$ is diagonal, column $z_j$ of $X$ is independent of $X_{-j}$.
Perturbing $p_j$ from zero adds $p_j z_jz_j^\top/n$ to $K$.
Differentiating $S_T(K)$ in that direction and averaging over $\mathbb{E}[z_jz_j^\top]=\lambda_j I_n$ produces the $\lambda_j$ term, while the direct signal gain on coordinate $j$ and the fourth-order Gaussian moment from $\beta_j$ leaking into $y$ produce the $\lambda_j^2$ term.

Theorem~\ref{thm:margin} separates signal from interference by powers of $\lambda_j$: whenever $C_1^{(T)}>0$ and $C_2^{(T)}>0$, every tail eigenvalue satisfying $\lambda_j<C_1^{(T)}/C_2^{(T)}$ has $\partial_{p_j}\mathcal{L}_T\vert_{p_j=0}>0$, so fitting it raises the loss at first order.
Theorem~\ref{thm:reversal} establishes when $C_1^{(T)}$ is positive and why deeper training loops reverse this pruning pressure.

\begin{theorem}[Short-loop pruning, long-loop reversal]
\label{thm:reversal}
Let $P_{-j}\ge 0$ have support $\mathcal{J}$ with $k=\lvert\mathcal{J}\rvert$, and let $K_{-j}=\tfrac1n X_{-j}P_{-j}X_{-j}^\top$.
\begin{enumerate}
\item \emph{Short-loop pruning.} For small steps $P_{-j}=\gamma\bar P$ ($\bar P\ge 0$ nonzero, $\gamma>0$ small) with $\bar q=\operatorname{tr}(\bar P\Sigma_{-j}^2)>0$,
\begin{align*}
C_1^{(T)}&=\tfrac{\sigma_\beta^2T(T-1)}{n}\,\bar q\,\gamma+O(\gamma^2)>0,\\
C_2^{(T)}&=2\sigma_\beta^2T+O(\gamma)>0.
\end{align*}
Hence $\partial_{p_j}\mathcal{L}_T\vert_{p_j=0}>0$ whenever $\lambda_j<C_1^{(T)}/C_2^{(T)}$, so training prunes weak tail directions.
\item \emph{Long-loop reversal.} On any contraction event $\mathcal{A}\subseteq\{\lVert K_{-j}\rVert\le 2-\delta\}$ measurable in $X_{\mathcal{J}}$ ($\Pr(\mathcal{A})>0$), let $\mathcal{L}_T[\mathcal{A}]=\mathbb{E}[\ell_T\mathbf{1}_{\mathcal{A}}]$ have coefficients $C_1^{(T)}[\mathcal{A}], C_2^{(T)}[\mathcal{A}]$:
\begin{itemize}[leftmargin=1.1em, itemsep=1pt, parsep=0pt, topsep=2pt, partopsep=0pt]
\item \emph{Gradient turns negative:} if $k\le n-2$, then $\partial_{p_j}\mathcal{L}_T[\mathcal{A}]\vert_{p_j=0}=-c_\star\lambda_j^2 T+o(T)<0$ ($c_\star>0$), so large $T$ rewards fitting coordinate $j$.
\item \emph{Interference flips sign:} let $\tau_{\mathrm{in}}=\sum_{m\notin\mathcal{J}\cup\{j\}}\lambda_m$ with $\sigma^2+\sigma_\beta^2\tau_{\mathrm{in}}>0$. If $1\le k\le n-4$, or if $k\ge n+4$ with equal $p_i$ on $\mathcal{J}$, then $C_1^{(T)}[\mathcal{A}]\to C_1^{(\infty)}[\mathcal{A}]<0$ as $T\to\infty$. Whenever $C_1^{(T_0)}[\mathcal{A}]>0$ at short depth $T_0$, which holds for small steps (Appendix~\ref{app:proofs}), $C_1^{(T)}[\mathcal{A}]$ flips from positive to negative.
\end{itemize}
\end{enumerate}
\end{theorem}

The small-step growth $C_1^{(T)}\propto T(T-1)$ in Part~1 holds only while $\gamma T\ll 1$, before the head has converged. A short loop has not yet inverted $K$, so adding a weak tail direction into $K$ injects step-size noise into the head and the optimizer prunes it.
Once $T$ is large enough that $S_T(K_{-j})$ approaches $K_{-j}^+$ on $\operatorname{range}(K_{-j})$ on $\mathcal{A}$, higher-order terms flip $C_1^{(T)}$ negative; on $\ker(K_{-j})$, the same sum grows as $T I$, so a rank-deficient $K_{-j}$ lets coordinate $j$ be fitted at rate $T$ through its nullspace, restoring the tail.
On a two-level spectrum, this pruning yields a strict local minimum of $\mathcal{L}_2$ and separates its limiting risk from that of the one-loop optimum.

\begin{corollary}[Two-loop local minimum and risk separation]
\label{cor:spiked}
Let $\Sigma=\mathrm{diag}(I_r,\lambda_L I_{d-r})$ with fixed tail mass $\tau_{\mathrm{tail}}=(d-r)\lambda_L>0$ and $r\le n$, let $P_0=\mathrm{diag}(u^\star(2) I_r,0)$ minimize $\mathcal{L}_2$ over equal-weight head preconditioners, and set $\sigma_{\mathrm{eff}}^2=\sigma^2+\sigma_\beta^2\tau_{\mathrm{tail}}$.
\begin{enumerate}
\item In the proportional regime $r/n\to\gamma\in(0,1]$ with small $\sigma_{\mathrm{eff}}^2/(n\sigma_\beta^2)$, $P_0$ is a strict local minimum of $\mathcal{L}_2$ over nonnegative diagonal $P\ge 0$ with all tail weights zero for all sufficiently large $d-r$.
\item As $d-r\to\infty$ at fixed $n$, the limit predictor $\hat\beta_\infty$ of any positive multiple $cP^\ast(1)$ converges to head ridge regression with effective ridge $\kappa\ge\tau_{\mathrm{tail}}$ and risk uniformly bounded over all $r\le n$, whereas $\mathcal{L}_\infty(P_0)=+\infty$ at $r\in\{n-1,n\}$.
\end{enumerate}
\end{corollary}

Thus the wide tail kept by $P^\ast(1)$ acts as an effective ridge penalty that keeps $\mathcal{L}_\infty$ finite across $r=n-1$, whereas pruning the tail at $P_0$ removes that ridge and makes $\mathcal{L}_\infty$ diverge. The proof, exact bounds, and finite-$n$ verification at $n=20$ for $r\in\{5,10,15,18,19,20\}$ appear in Appendix~\ref{app:proofs}.

\begin{figure*}[t]
\centering
\includegraphics[width=0.70\textwidth]{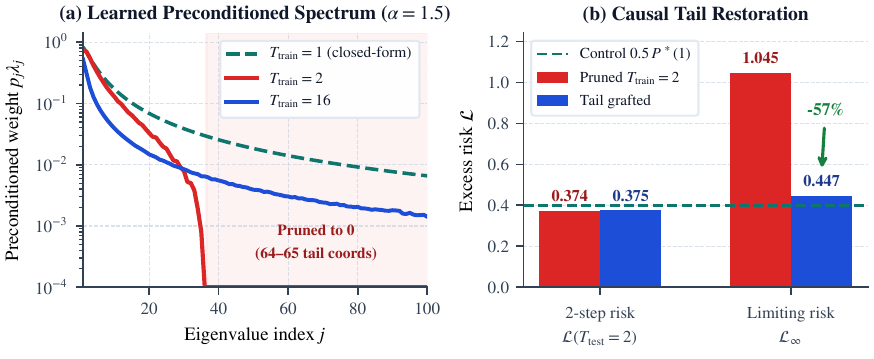}
\caption{\textbf{Short-loop training zeroes the spectral tail, and grafting back only the pruned tail removes most of the limiting risk increase.}
Diagonal looped linear regression with $P\ge 0$ at $\alpha=1.5$, $d=100$, $n_{\mathrm{train}}=n_{\mathrm{test}}=20$, and $\sigma=0.5$.
(a)~Learned preconditioned spectrum $p_j\lambda_j$ on a log scale clipped at $10^{-4}$. Both $T_{\mathrm{train}}=1$ and $T_{\mathrm{train}}=16$ retain the full tail, whereas $T_{\mathrm{train}}=2$ drives 64--65 of 100 coordinates to zero.
(b)~Causal tail restoration over 299 of 300 non-diverging prompts. Grafting the tail of $0.5\,P^\ast(1)$ onto only the 65 zeroed coordinates leaves two-step risk nearly unchanged while cutting $\mathcal{L}_\infty$ by 57\%, close to the tail-preserving control $0.5\,P^\ast(1)$.}
\label{fig:spectrum-graft}
\end{figure*}

\paragraph{Simulation results.}
Fig.~\ref{fig:spectral-sharpening}(a) shows this U-shaped trajectory at $\alpha=1.5$ and $n_{\mathrm{train}}=20$. The positive tail gradient zeroes 65 of 100 coordinates under $P\ge 0$ (Fig.~\ref{fig:spectrum-graft}a) and pushes 60.6 coordinates negative unconstrained, dropping $R_{10}(P_+\Sigma)$ to 15.2 at $T_{\mathrm{train}}=2$ before $T_{\mathrm{train}}=16$ restores it past the one-loop level.
No finite $k^\star$ satisfies $r_k\ge n$ at $T_{\mathrm{train}}\in\{2,4\}$; by $T_{\mathrm{train}}=16$, $k^\star$ returns to its one-loop value of 14.
Plugging the trained $T_{\mathrm{train}}=2$ preconditioner into the closed-form $C_1^{(2)}/C_2^{(2)}$ threshold of Appendix~\ref{app:proofs} matches its pruned coordinates with 100\% agreement under $P\ge 0$ and 99\% unconstrained.

\subsection{Statistical Overthinking}
\label{sec:overthinking}

Tail pruning during short-loop training directly causes degradation when more loops are run at test time.
Each extra test loop relaxes the implicit ridge regularization of stopping the forward pass early \citep{ali2019continuous} and moves $\hat\beta_{T_{\mathrm{test}}}$ toward the unregularized limit predictor $\hat\beta_\infty$ of Sec.~\ref{sec:setup}.
Proposition~\ref{prop:cutoff} links hard tail pruning to the exact Gaussian OLS double-descent risk of \citet{belkin2020two}.

\begin{proposition}[Hard-cutoff double descent]
\label{prop:cutoff}
Let $P\ge0$ be diagonal with support $S$, $\lvert S\rvert=k\le n-2$, and tail mass $\tau_{S^c}=\sum_{j\notin S}\lambda_j$.
Then $\hat\beta_\infty$ is ordinary least squares on $S$, whatever the values of $P_S$, and
\begin{equation}
\begin{split}
\mathcal{L}_\infty(P)&=\sigma_\beta^2\tau_{S^c}\\
&\quad+\bigl(\sigma^2+\sigma_\beta^2\tau_{S^c}\bigr)\frac{k}{n-k-1}.
\end{split}
\label{eq:cutoff}
\end{equation}
For $k\in\{n-1,n\}$, $\mathcal{L}_\infty(P)=+\infty$.
\end{proposition}

The pruned tail enters the residuals as effective noise of variance $\sigma_\beta^2\tau_{S^c}$, and OLS on the retained $k$ directions inflates the combined noise $(\sigma^2+\sigma_\beta^2\tau_{S^c})$ by the inverse-Wishart factor $k/(n-k-1)$, which diverges at the double-descent threshold $k=n-1$ \citep{belkin2019reconciling,hastie2022surprises}.
When more than $n$ coordinates remain positive, $\hat\beta_\infty$ is instead minimum-norm interpolation under the induced covariance $P\Sigma$: by \citet{bartlett2020benign} and \citet{tsigler2023benign}, interpolation remains benign only when the tail effective rank is large relative to $n$. At $T_{\mathrm{train}}=2$, dropping $R_{10}(P_+\Sigma)$ below $n_{\mathrm{train}}$ alongside the loss of any finite $k^\star$ leaves too little tail capacity for benign interpolation.
Because rare large-norm draws make unconditional $\mathcal{L}_T(P)$ diverge as $T\to\infty$, our asymptotic analysis studies $\hat\beta_\infty$ and the contraction event $\mathcal{S}_\delta=\{\lVert K\rVert\le 2-\delta\}$ (Appendix~\ref{app:proofs}).

\paragraph{Tail pruning versus interpolation.}
Under $P\ge 0$, $T_{\mathrm{train}}=2$ retains 35 of 100 coordinates ($R_{10}=13.5<n_{\mathrm{train}}=20$), eliminating any finite $k^\star$.
Across the 299 of 300 convergent prompts, the pruned model has two-step risk 0.374 and limiting risk 1.045 (Fig.~\ref{fig:spectrum-graft}b); unconstrained training further amplifies this rise through negative tail entries (Fig.~\ref{fig:spectral-sharpening}b).
To test causality, we hold those 35 retained coordinates fixed and graft the tail of $0.5\,P^\ast(1)$ onto only the 65 zeroed coordinates; scaling $P^\ast(1)$ by $0.5$ keeps $\lambda_{\max}(K)<2$ on all test prompts without changing its relative spectrum $R_{10}$.
Two-step risk shifts by only 0.001 from 0.374 to 0.375, Bartlett's $k^\star$ returns to 20, and $\mathcal{L}_\infty$ drops by 57\% to 0.447, approaching the tail-preserving control $0.5\,P^{\ast}(1)$.
Thus the limiting risk increase is driven by the pruned tail rather than by convergence to an interpolator itself.

\section{Extrapolation and Full-Matrix Linear Attention}
\label{sec:attention}

\subsection{Extrapolation over Depth and Context Length}
\label{sec:extrapolation}

Depth extrapolation and context-length extrapolation interact through the balance between the test context length $n_{\mathrm{test}}$ and the effective tail rank $R_{10}$ retained by $P$.
A longer test context supplies more samples to estimate the retained head directions and moves away from the interpolation peak, whereas a shorter context pushes the leading retained modes onto the peak and exposes unconstrained models to finite-sample instability.

\begin{figure*}[t]
\centering
\includegraphics[width=0.68\textwidth]{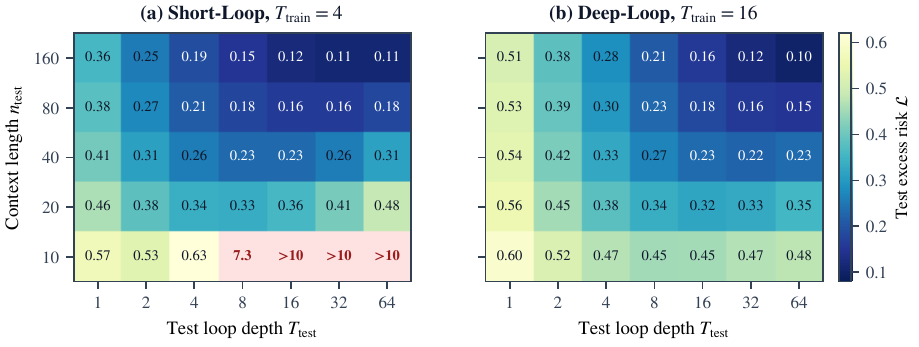}
\caption{\textbf{Overthinking after short-loop training intensifies at short contexts and vanishes at long contexts; deep-loop training largely suppresses it.}
Excess risk $\mathcal{L}$ of linear looped in-context regression with unconstrained diagonal $P$ at $d=100$, $\alpha=1.5$, $\sigma=0.5$, and $n_{\mathrm{train}}=20$, averaged over 5 seeds across test depth $T_{\mathrm{test}}$ and context length $n_{\mathrm{test}}$.
(a)~At $T_{\mathrm{train}}=4$, the optimal $T_{\mathrm{test}}$ grows with $n_{\mathrm{test}}$, and risk explodes at $n_{\mathrm{test}}=10$, marked in red where $\mathcal{L}>1.5$.
(b)~At $T_{\mathrm{train}}=16$, every cell stays at or below 0.60 and risk increases by at most 0.03 from $T_{\mathrm{test}}=16$ to 64.}
\label{fig:extrapolation}
\end{figure*}

Fig.~\ref{fig:extrapolation}(a) separates three context-length regimes for the short-loop model ($T_{\mathrm{train}}=4$) as $n_{\mathrm{test}}$ varies.
At $n_{\mathrm{test}}=n_{\mathrm{train}}=20$, same-length overthinking sets in past $T_{\mathrm{test}}=8$, lifting the risk to 0.48 by $T_{\mathrm{test}}=64$.
When the test context shrinks to $n_{\mathrm{test}}=10$, short-context blow-up drives risk above 10 by $T_{\mathrm{test}}\ge 16$ as the retained head modes approach the interpolation threshold and unconstrained negative tail entries amplify the divergence.
At $n_{\mathrm{test}}=160$, long-context recovery moves the model away from the interpolation threshold, so extra loops again reduce risk monotonically down to 0.11.
Deep-loop training at $T_{\mathrm{train}}=16$ removes the short-context blow-up and holds overthinking in check (Fig.~\ref{fig:extrapolation}b), keeping every cell at or below 0.60 and reaching 0.10 on long contexts.

\subsection{Speed--Extrapolation Tradeoff}
\label{sec:tradeoff}

\begin{figure}[t]
\centering
\includegraphics[width=0.72\columnwidth]{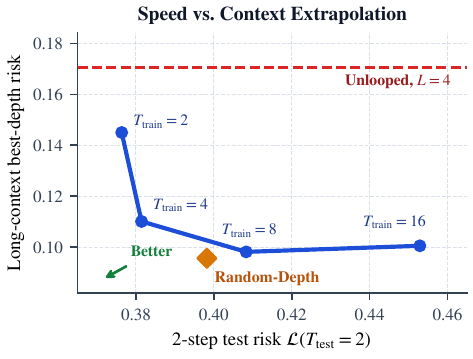}
\caption{\textbf{Deeper training buys long-context extrapolation at a cost in two-step risk, while randomized depth breaks the fixed-depth frontier.}
Best-depth risk at $n_{\mathrm{test}}=160$ versus two-step risk at $n_{\mathrm{test}}=20$ in the Fig.~\ref{fig:extrapolation} setup, averaged over 5 seeds, comparing fixed-depth loops $T_{\mathrm{train}}\in\{2,4,8,16\}$, randomized depth on $[1,16]$, and the unlooped 4-layer baseline shown as a red dashed line. Lower left is better.}
\label{fig:tradeoff}
\end{figure}

Short-loop training is appealing because it lowers early-step risk, at the price of losing long-context extrapolation.
Fig.~\ref{fig:tradeoff} maps this frontier. Deeper fixed loops trade higher two-step risk for lower long-context risk; an unlooped 4-layer model sits at the fast-but-non-extrapolating extreme.
Randomized-depth training breaks this fixed-depth frontier, matching $T_{\mathrm{train}}=16$ on long contexts (0.096 vs.\ 0.101) and cutting two-step risk from 0.453 to 0.398.

Test-time step-size decay reduces but does not eliminate short-loop overthinking without retraining.
Multiplying step $t$ by $\eta_t=1/(1+c\,t)$ leaves the pruned preconditioner $P$ and its tail rank $R_{10}$ unchanged, acting only as soft test-time early stopping.
Strengthening step decay from $c=0.2$ to $1.0$ cuts same-length overthinking at $n_{\mathrm{test}}=20$ by up to 32\%, but worsens long-context risk at $n_{\mathrm{test}}=160$ by 16\% to 65\% (Appendix~\ref{app:details}).
Retaining the tail via $T_{\mathrm{train}}=16$ improves both settings at once, showing that step-size scheduling cannot replace a tail-preserving preconditioner.

\subsection{Full-Matrix Linear Attention}
\label{sec:fullmatrix}

A linear attention layer parameterizes an unconstrained matrix $P=W_K^\top W_Q\in\mathbb{R}^{d\times d}$, yielding a non-symmetric Gram matrix $K=\tfrac1nXPX^\top$ and prediction $\hat y_T=\tfrac1nx_q^\top PX^\top S_T(K)\,y$ \citep{yang2024looped,gatmiry2024can}.
Proposition~\ref{prop:full} extends the diagonal mechanism to full matrices.

\begin{proposition}[Full-matrix reduction]
\label{prop:full}
Let $P\in\mathbb{R}^{d\times d}$ be unconstrained.
\begin{enumerate}
\item[(a)] \emph{One loop.} $\mathcal{L}_1$ is a strictly convex quadratic on $\mathbb{R}^{d\times d}$ whose unique minimizer is the diagonal $P^{\ast}(1)$ of Eq.~\eqref{eq:p1}.
\item[(b)] \emph{Invariance.} For every $T\ge1$, diagonal matrices are invariant under the gradient flow of $\mathcal{L}_T$, with $\partial\mathcal{L}_T/\partial P_{jj}$ at $\operatorname{diag}(P_{-j},0)$ given by Proposition~\ref{prop:one-loop} ($T=1$) and Eq.~\eqref{eq:margin} ($T\ge 2$).
\item[(c)] \emph{Noise decomposition.} If $\Pr(\det XPX^\top\ne0)=1$, the algebraic limit predictor $\hat y_\infty=x_q^\top PX^\top(XPX^\top)^{-1}y$, attained as $T\to\infty$ whenever $\rho(I-K)<1$, satisfies
\begin{align*}
\mathcal{L}_\infty(P;\sigma^2)&=\mathcal{L}_\infty(P;0)+\sigma^2V(P),\\
V(P)&=\mathbb{E}\bigl\lVert x_q^\top PX^\top(XPX^\top)^{-1}\bigr\rVert_2^2.
\end{align*}
If $P$ vanishes on $S^c$ with $\lvert S\rvert=k\ge n$, then $\mathcal{L}_\infty=\sigma_\beta^2B_S+\sigma_\beta^2\tau_{S^c}+(\sigma^2+\sigma_\beta^2\tau_{S^c})V_S$, with squared bias $B_S\ge0$ on $S$ and noise factor $V_S=V(P)$, which diverges at $k=n$.
\end{enumerate}
\end{proposition}

At any diagonal $P$, coordinate sign-flip symmetry of $\mathcal{N}(0,\Sigma)$ makes every off-diagonal population gradient vanish, leaving the diagonal subspace invariant; label noise enters $\mathcal{L}_\infty$ only through $V(P)$.
Part~(c) also explains why noiseless context labels are not immune once the tail is pruned ($\tau_{S^c}>0$): the pruned tail acts as effective noise of variance $\sigma_\beta^2\tau_{S^c}$, and adding label noise $\sigma^2$ amplifies the variance term by $1+\sigma^2/(\sigma_\beta^2\tau_{S^c})$.

\begin{figure*}[t]
\centering
\includegraphics[width=0.55\textwidth]{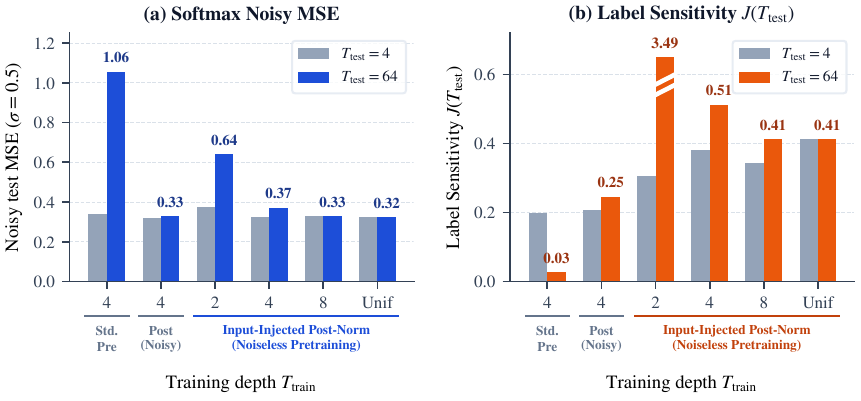}
\caption{\textbf{Standard Pre-Norm collapses dynamically, Input-Injected Post-Norm overthinks statistically after short training, and Label Sensitivity separates the two.}
Looped softmax Transformers on in-context regression at $d=64$, $\alpha=1.5$, and $n_{\mathrm{train}}=n_{\mathrm{test}}=20$, averaged over 3 seeds at $\sigma=0.5$ and $T_{\mathrm{test}}\in\{4,64\}$. ``Unif'' denotes randomized depth on $[1,16]$.
(a)~Test MSE against the noiseless target.
(b)~Label Sensitivity $J(T_{\mathrm{test}})$, where the clipped $T_{\mathrm{train}}=2$ bar at $T_{\mathrm{test}}=64$ equals 3.49.}
\label{fig:softmax-boundary}
\end{figure*}

\begin{table}[t]
\caption{\textbf{Short-loop full-matrix linear attention exhibits elevated deep-test risk even on convergent prompts.}
Excess risk $\mathcal{L}$ at $d=100$, $\alpha=1.5$, $n_{\mathrm{train}}=n_{\mathrm{test}}=20$, and $\sigma=0.5$, averaged over 5 seeds.
The first and last columns evaluate a 512-prompt noisy batch; the middle columns evaluate the convergent subset with spectral radius $\rho(I-K)<1$ among its first 300 prompts at $T_{\mathrm{test}}=64$ under noisy $\sigma=0.5$ and clean $\sigma=0$ labels, along with its share.}
\label{tab:attn}
\centering\footnotesize\setlength{\tabcolsep}{2.2pt}
\begin{tabular}{@{}lccccc@{}}
\toprule
 & $T_{\mathrm{test}}{=}4$ & \multicolumn{3}{c}{$T_{\mathrm{test}}{=}64,\ \rho(I{-}K){<}1$} & $T_{\mathrm{test}}{=}64$\\
\cmidrule(lr){3-5}
Model & noisy & share & noisy & clean & all noisy\\
\midrule
Fixed $T_{\mathrm{train}}{=}2$ & 0.358 & 63.7\% & 0.538 & 0.270 & $1.4{\times}10^{13}$\\
Fixed $T_{\mathrm{train}}{=}4$ & 0.355 & 98.5\% & 0.533 & 0.262 & 46.7\\
Fixed $T_{\mathrm{train}}{=}8$ & 0.365 & 100\% & 0.454 & 0.237 & 0.447\\
Fixed $T_{\mathrm{train}}{=}16$ & 0.396 & 100\% & 0.378 & 0.219 & 0.381\\
Rand.\ Unif & 0.363 & 100\% & 0.442 & 0.231 & 0.437\\
\bottomrule
\end{tabular}
\end{table}

Table~\ref{tab:attn} shows that freely trained full-matrix linear attention reproduces this short-loop versus deep-loop separation, while an unlooped 4-layer baseline attains 0.348 at $T_{\mathrm{test}}=4$ and cannot extrapolate.
At $T_{\mathrm{train}}=4$, 98.5\% of the 300 checked prompts converge under $\rho(I-K)<1$, yet their noisy risk at $T_{\mathrm{test}}=64$ reaches 0.533, doubling their clean risk and staying far above $T_{\mathrm{train}}=16$. The remaining rare diverging draws dominate the 512-prompt averages in the last column.

\section{Nonlinear Softmax Boundary and Label Sensitivity}
\label{sec:softmax}

Our linear analysis yields a direct probe for nonlinear architectures. In Proposition~\ref{prop:full}(c), the limiting label-noise variance is governed by $V(P)=\mathbb{E}\,\lVert\nabla_y\hat y_\infty\rVert_2^2$.
We generalize this quantity to arbitrary models as \emph{Label Sensitivity}, defined as $J(T_{\mathrm{test}})=\mathbb{E}\,\lVert\nabla_{y}\,\hat y_q(T_{\mathrm{test}})\rVert_2^2$ for regression and $J(T_{\mathrm{test}})=\mathbb{E}\,\lVert\partial p_q(T_{\mathrm{test}})/\partial Y\rVert_F^2$ for classification, where $p_q$ is the predicted class distribution and $Y$ the one-hot context labels. Neither form requires a query label.
Dynamical failure takes two forms: unbounded divergence, where hidden norms and $J$ both blow up, and state drift that forgets the prompt, where hidden norms grow while $J\to 0$. When hidden states stay bounded, rising $J(T_{\mathrm{test}})$ signals growing sensitivity to context-label noise; overthinking occurs when this variance cost outweighs any further reduction in conditional mean error.

We test this probe on a single weight-tied softmax block of width 128 with 4 heads trained on the Sec.~\ref{sec:setup} regression task with $d=64$, $\alpha=1.5$, and $n_{\mathrm{train}}=20$. We compare \emph{Standard Pre-Norm}, a pre-RMSNorm residual block, against \emph{Input-Injected Post-Norm}, which injects the embedded prompt $h_0$ at each loop with output RMSNorm to keep hidden states bounded, under noiseless or noisy ($\sigma=0.5$) training labels.

\begin{figure*}[t]
\centering
\includegraphics[width=0.52\textwidth]{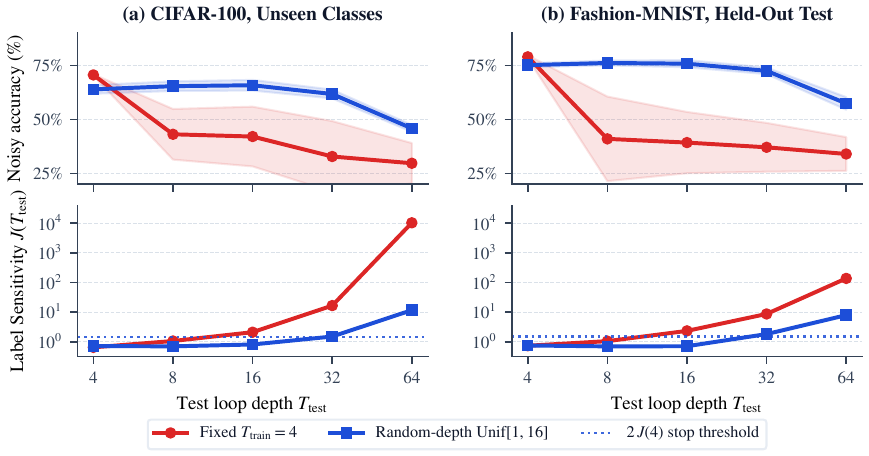}
\caption{\textbf{On real-data classification, fixed-depth loops lose most accuracy as Label Sensitivity rises, while randomized depth delays both.}
Top panels show accuracy under 25\% label flips at $n=16$ and bottom panels show $J(T_{\mathrm{test}})$ on a log scale for (a)~CIFAR-100 on 40 unseen classes and (b)~Fashion-MNIST, with $\pm 1$ s.d.\ bands over 3 seeds. The dotted line marks $2J(4)$ for $\mathrm{Unif}[1,16]$.}
\label{fig:real-diagnostic}
\end{figure*}

\paragraph{Extrapolation regimes and nonlinear boundaries.}
Fig.~\ref{fig:softmax-boundary} separates three behaviors across architectures and training depths.
\begin{itemize}[leftmargin=1.1em, itemsep=2pt, parsep=0pt, topsep=2pt, partopsep=0pt]
\item \emph{Input-forgetting collapse} occurs in Standard Pre-Norm at $T_{\mathrm{train}}=4$. Noisy MSE rises to the unit-variance baseline while hidden-state norms blow up to 340.7, whereas every Input-Injected model stays near 11 and $J$ drops toward zero.
\item \emph{Statistical overthinking} emerges in Input-Injected Post-Norm after short noiseless training. Hidden states stay bounded as $T_{\mathrm{train}}=2$ and $4$ degrade with rising $J$; at $T_{\mathrm{train}}=4$, test MSE climbs even though the relative state update at $T_{\mathrm{test}}=63$ drops to $3.4\times 10^{-3}$ at $n_{\mathrm{test}}=20$ and $1.4\times 10^{-6}$ at $n_{\mathrm{test}}=40$.
\item \emph{Benign extrapolation} holds for deep ($T_{\mathrm{train}}=8$) and randomized-depth ($\mathrm{Unif}[1,16]$) loops. Noisy training stabilizes softmax loops once $T_{\mathrm{train}}\ge 4$, consistent with the weaker tail pruning predicted by $C_1^{(T)}$ (Appendix~\ref{app:proofs}), whereas $T_{\mathrm{train}}=2$ still degrades from 0.33 to 1.59 as $J$ climbs from 0.15 to 1.78.
\end{itemize}

\begin{table}[t]
\caption{\textbf{Extra loops can improve the conditional mean prediction while increasing test error.}
Changes from $T_{\mathrm{test}}=4$ to $64$ for noiseless Input-Injected Post-Norm over 3 seeds and 256 prompts $\times$ 32 noise draws at $\sigma=0.5$, computed before rounding; endpoints appear in Appendix~\ref{app:details}.}
\label{tab:softmax-decomp}
\centering\footnotesize\setlength{\tabcolsep}{2.6pt}
\begin{tabular}{@{}lccccc@{}}
\toprule
$T_{\mathrm{train}}$ & $n$ & $\Delta$MSE & $\Delta$Mean err. & $\Delta\operatorname{Var}_\varepsilon$ & $\Delta(\sigma^2 J)$\\
\midrule
4 & 10 & $+0.187$ & $+0.086$ & $+0.101$ & $+0.106$\\
4 & 20 & $+0.036$ & $-0.013$ & $+0.049$ & $+0.059$\\
8 & 20 & $-0.024$ & $-0.052$ & $+0.028$ & $+0.028$\\
Unif & 20 & $-0.009$ & $-0.011$ & $+0.002$ & $0.000$\\
\bottomrule
\end{tabular}
\end{table}

\paragraph{When does noise amplification increase test error?}
To separate bias drift from noise variance, we freeze the trained weights and evaluate 256 prompts under 32 independent noise draws at $\sigma=0.5$.
Writing $\bar y_q=\mathbb{E}_\varepsilon[\hat y_q\mid X,\beta,x_q]$, total variance splits test MSE into conditional mean error $\mathbb{E}[(\bar y_q-x_q^\top\beta)^2]$ and prediction variance $\mathbb{E}[\operatorname{Var}_\varepsilon(\hat y_q\mid X,\beta,x_q)]$ (Table~\ref{tab:softmax-decomp}; endpoints in Appendix~\ref{app:details}).
Even in nonlinear softmax attention, predictions respond nearly linearly to label noise, so $\sigma^2 J$ tracks measured noise variance quantitatively. Across 60 settings spanning three regimes, $n_{\mathrm{test}}\in\{10,20,40,60\}$, and $T_{\mathrm{test}}\in\{4,8,16,32,64\}$, $\operatorname{Var}_\varepsilon/(\sigma^2 J)$ stays in $[0.923,1.007]$ with mean $0.969$, while squared deviation from noiseless predictions stays below $0.012$.
At $n_{\mathrm{test}}=20$, $T_{\mathrm{train}}=4$ and $\mathrm{Unif}[1,16]$ start from the same noise variance of $0.102$ and cut mean error nearly equally, yet $T_{\mathrm{train}}=4$ degrades as its variance jumps $+0.049$ against $+0.002$.
Fixed $T_{\mathrm{train}}=8$ shows why rising $J$ alone does not imply overthinking: its noise variance rises $+0.028$, but a 0.052 reduction in mean error still lowers total MSE.
Longer contexts attenuate short-loop degradation, reducing the four-loop MSE rise from $+0.187$ at $n_{\mathrm{test}}=10$ to $+0.009$ at $n_{\mathrm{test}}=60$.
Untied input and output blocks preserve the same depth separation (Appendix~\ref{app:ablation}).

\section{Real-World Classification and LLM Probe}
\label{sec:real}

We next evaluate the Input-Injected Post-Norm block on 4-way in-context classification with $n=16$ examples, 0\% training flips, and 25\% test flips over frozen 64-dimensional features from CIFAR-100, Fashion-MNIST, and 20 Newsgroups (splits in Appendix~\ref{app:details}; Digits regression in Appendix~\ref{app:digits}). All three have $R_{10}\in[37.2,51.9]>n$.

\paragraph{Real features and test-time stopping.}
Fixed $T_{\mathrm{train}}=4$ loses at least 40 points under 25\% flips on CIFAR-100 and Fashion-MNIST (Fig.~\ref{fig:real-diagnostic}) and drops 20 Newsgroups to chance as $J$ rises by orders of magnitude.
Accuracy also falls at 0\% flips, consistent with residual feature uncertainty, and neither fixed $T_{\mathrm{train}}=8$ nor 20\% noisy training prevents collapse by $T_{\mathrm{test}}=64$ (Appendix~\ref{app:details}); only $\mathrm{Unif}[1,16]$ delays collapse through $T_{\mathrm{test}}=16$--$64$.
For prompt $i$, define $J_i(T)=\lVert\partial p_{q,i}(T)/\partial Y_i\rVert_F^2$ on $T\in\{4,8,16,32,64\}$. Stopping before the first crossing $J_i(T)>2J_i(4)$, or at $64$ if uncrossed, recovers 32.6 to 46.1 points over $T_{\mathrm{test}}=64$ on fixed $T_{\mathrm{train}}=4$, whereas hidden-state drift almost never triggers and prediction stability loses another 13 to 28 points.
Predictive entropy at $\tau_H=0.6$ slightly beats $J_i$ on fixed $T_{\mathrm{train}}=4$ but degrades on $\mathrm{Unif}[1,16]$, whereas $J_i$ stays consistent across both regimes without tuning (Appendix~\ref{app:details}).

\begin{table}[t]
\caption{\textbf{Looped LLM probe on 4-way AG News with \texttt{ByteDance/Ouro-1.4B} trained at $T_{\mathrm{train}}=4$.}
Over 200 episodes at $n=24$ with labels \texttt{A/B/C/D}, we report 0\%/25\% flip accuracy, 25\%-flip $P(\texttt{A--D})$ and $\lVert h_T\rVert$, and $J_{\mathrm{logit}}$ over 40 episodes $\times$ 4 flips.}
\label{tab:ouro}
\centering\footnotesize\setlength{\tabcolsep}{2.8pt}
\begin{tabular}{@{}lcccc@{}}
\toprule
$T_{\mathrm{test}}$ & Acc (0\%/25\%) & $P(\texttt{A--D})$ & $\lVert h_T\rVert$ & $J_{\mathrm{logit}}$ (0\%/25\%)\\
\midrule
2 & 58.5 / 46.5 & 0.993 & 36.6 & 0.144 / 0.144\\
4 & \textbf{67.5 / 50.5} & 0.992 & 36.2 & 0.169 / 0.134\\
6 & 63.0 / 44.5 & 0.988 & 36.1 & 0.125 / 0.104\\
8 & 61.0 / 44.0 & 0.987 & 36.0 & 0.142 / 0.129\\
12 & 56.0 / 42.0 & 0.955 & 36.8 & 0.407 / 0.242\\
16 & 49.5 / 39.5 & 0.863 & 37.8 & \textbf{0.846 / 0.862}\\
\bottomrule
\end{tabular}
\end{table}

\paragraph{Open-weight looped LLM probe.}
We probe \texttt{ByteDance/Ouro-1.4B}, trained at $T_{\mathrm{train}}=4$, on 200 paired 4-way AG News episodes at $n=24$ (Table~\ref{tab:ouro}).
We track valid-label probability $P(\texttt{A--D})$, \texttt{lm\_head} hidden norm $\lVert h_T\rVert$, and logit sensitivity $J_{\mathrm{logit}}=\mathbb{E}\lVert\Delta(z_{\mathrm{cand}}-\bar z_{\mathrm{cand}})\rVert_2^2$, the mean squared shift in centered candidate logits under one context-label flip, avoiding softmax saturation.
From $T_{\mathrm{test}}=4$ to $16$, $\lVert h_T\rVert$ stays bounded and valid-label mass remains high, while 1-step drift drops from $0.165$ to $0.077$ and predictive entropy drops from $1.292$ to $1.252$, ruling out norm blow-up, uniform collapse, or off-label format collapse.
Over the same loops, accuracy falls 18.0 clean and 11.0 noisy points, while $J_{\mathrm{logit}}$ rises from $T_{\mathrm{test}}=12$ to $5.0\times$ clean and $6.4\times$ noisy its four-loop value by $T_{\mathrm{test}}=16$.
Doubling the context to $n=48$ delays clean-label loss through $T_{\mathrm{test}}=8$, yet by $T_{\mathrm{test}}=16$ accuracy still falls 14.5 clean and 17.0 noisy points as drift drops to 0.043 and $J_{\mathrm{logit}}$ rises $5.8\times$ clean and $18.9\times$ noisy (Appendix~\ref{app:details}).

\section{Discussion}
\label{sec:discussion}

A stable looped iteration can still converge to a statistically poor predictor.
In linear attention, training depth sets which spectral directions remain available to absorb noise once extra test loops relax implicit regularization.
In nonlinear softmax regression, extra loops can improve the conditional mean while amplifying label noise; overthinking occurs when the variance cost exceeds that mean gain.
Randomized depth \citep{geiping2025scaling} curbs variance growth while keeping early-step speed.

\paragraph{Limitations.}
Our theory characterizes spectral sharpening in linear attention via local gradients, a two-level local minimum, and long-loop reversal; global training dynamics over general spectra and softmax attention remain open.
Our LLM probe tests in-context classification on \texttt{Ouro-1.4B}, leaving open-ended multi-step reasoning for future work.

\ifdefined\ispreprint\else
\section*{Impact Statement}
This paper analyzes why extra inference loops can degrade looped models and proposes a diagnostic that needs no query label.
It may help practitioners avoid wasted compute and silent accuracy loss when they scale test-time depth.
It introduces no new capability, and we see no societal consequences beyond those of machine learning in general.
\fi

\bibliography{references}
\bibliographystyle{icml2026}

\newpage
\appendix
\onecolumn

\section{Complete Proofs}
\label{app:proofs}

Throughout this appendix, $X\in\mathbb{R}^{n\times d}$ has i.i.d.\ rows $x_i\sim\mathcal{N}(0,\Sigma)$ with $\Sigma=\mathrm{diag}(\lambda_1,\dots,\lambda_d)$, $\lambda_m>0$, so the columns $z_1,\dots,z_d\in\mathbb{R}^n$ are independent with $z_m\sim\mathcal{N}(0,\lambda_m I_n)$.
We write $\tau=\operatorname{tr}\Sigma$, $\nu=\sigma^2/\sigma_\beta^2$, $u_m=p_m\lambda_m$, $A=I_n-K$, and $S_T(K)=\sum_{t=0}^{T-1}(I_n-K)^t$.
We recall the standard isotropic Gaussian moment identities for $z\sim\mathcal{N}(0,\lambda I_n)$ and fixed matrices $U,V\in\mathbb{R}^{n\times n}$:
$\mathbb{E}[zz^\top]=\lambda I_n$, $\mathbb{E}[\lVert z\rVert^4]=n(n+2)\lambda^2$, and by Isserlis' theorem,
$\mathbb{E}[(z^\top U z)(z^\top V z)]=\lambda^2[\operatorname{tr}U\operatorname{tr}V+\operatorname{tr}(UV)+\operatorname{tr}(UV^\top)]$.

\subsection{Proof of Proposition~\ref{prop:one-loop}}

At $T=1$, $S_1=I_n$ and $\hat\beta_1=P\hat S\beta+\tfrac1n PX^\top\varepsilon$ where $\hat S=\tfrac1n X^\top X$ has entries $\hat S_{jk}=\tfrac1n z_j^\top z_k$.
Because $x_q$, $\beta$, and $\varepsilon$ are independent with zero mean,
\[
\mathcal{L}_1(P)=\sigma_\beta^2\sum_{j=1}^d\lambda_j\sum_{k=1}^d\mathbb{E}\bigl[(p_j\hat S_{jk}-\delta_{jk})^2\bigr]+\frac{\sigma^2}{n}\sum_{j=1}^d\lambda_j^2 p_j^2.
\]
Using $\mathbb{E}[\hat S_{jj}]=\lambda_j$, $\mathbb{E}[\hat S_{jj}^2]=\tfrac{n+2}{n}\lambda_j^2$, and $\mathbb{E}[\hat S_{jk}^2]=\tfrac{1}{n}\lambda_j\lambda_k$ for $k\ne j$, we obtain $\sum_{k=1}^d\mathbb{E}[\hat S_{jk}^2]=\lambda_j^2(1+\tfrac1n)+\tfrac{\lambda_j\tau}{n}$.
Substituting into $\mathcal{L}_1(P)$ yields the separable strictly convex quadratic
\[
\mathcal{L}_1(P)=\sigma_\beta^2\tau+\sum_{j=1}^d\bigl[-2\sigma_\beta^2\lambda_j^2 p_j+c_j p_j^2\bigr],\qquad
c_j=\lambda_j^2\Bigl[\sigma_\beta^2\lambda_j\Bigl(1+\frac1n\Bigr)+\frac{\sigma_\beta^2\tau+\sigma^2}{n}\Bigr]>0.
\]
Setting $\partial\mathcal{L}_1/\partial p_j=0$ gives the unique minimizer $p_j^\ast(1)=\sigma_\beta^2\lambda_j^2/c_j=n/[(n+1)\lambda_j+\tau+\nu]>0$, which is strictly increasing in $j$ because $\lambda_j=j^{-\alpha}$ is strictly decreasing.
Evaluating at $p_j=0$ gives $-\partial_{p_j}\mathcal{L}_1(P)\vert_{p_j=0}=2\sigma_\beta^2\lambda_j^2>0$ independently of $P_{-j}$. \hfill$\square$

\subsection{Proof of Theorem~\ref{thm:margin} and Closed Form at $T=2$}

Define the symmetric $n\times n$ matrices $K^\Sigma=\tfrac1n X\Sigma PX^\top$, $K^{(2)}=\tfrac1n XP\Sigma PX^\top$, $N=XX^\top$, and $Q=\sigma_\beta^2 N+\sigma^2 I_n$.
For any diagonal $P$, $G_T=\tfrac1n PX^\top S_T(K)$ yields the exact conditional excess risk
\begin{equation}
\ell_T(P;X)=\sigma_\beta^2\tau-2\sigma_\beta^2\operatorname{tr}(S_T K^\Sigma)+\frac{1}{n}\operatorname{tr}(S_T Q S_T K^{(2)}).
\label{eq:app-trace}
\end{equation}
Indeed, $\hat\beta_T-\beta=(G_T X-I_d)\beta+G_T\varepsilon$, and averaging over $(x_q,\beta,\varepsilon)$ gives $\sigma_\beta^2\operatorname{tr}[\Sigma(G_T X-I)(G_T X-I)^\top]+\sigma^2\operatorname{tr}[\Sigma G_T G_T^\top]$, which simplifies to Eq.~\eqref{eq:app-trace} via cyclic trace invariance and $\Sigma P=P\Sigma$.

Fix coordinate $j$, let $z=z_j$, $E=\tfrac1n zz^\top$, and denote quantities with $p_j=0$ by subscript $-j$, so $K=K_{-j}+p_j E$, $K^\Sigma=K_{-j}^\Sigma+p_j\lambda_j E$, $K^{(2)}=K_{-j}^{(2)}+p_j^2\lambda_j E$, and $Q=Q_{-j}+\sigma_\beta^2 zz^\top$.
Because $\ell_T(P;X)$ is a polynomial in $(p_j,X)$ with finite Gaussian moments, differentiation commutes with expectation over any event $\mathcal{A}$ measurable with respect to $X_{-j}$.
Writing $A_{-j}=I_n-K_{-j}$, $S=S_T(K_{-j})$, $\Phi_T=\sum_{r=0}^{T-2}(r+1)A_{-j}^r$, and letting $D=DS_T(K_{-j})[E]=-\sum_{r=0}^{T-2}\sum_{a+b=r}A_{-j}^a E A_{-j}^b$ be the Fr\'echet derivative of $S_T$ at $K_{-j}$ along $E$, differentiating Eq.~\eqref{eq:app-trace} at $p_j=0$ gives
\[
\frac{\partial \ell_T}{\partial p_j}\bigg\vert_{p_j=0}
=-\frac{2\sigma_\beta^2\lambda_j}{n}z^\top S z
-2\sigma_\beta^2\operatorname{tr}(D K_{-j}^\Sigma)
+\frac{2}{n}\operatorname{tr}(D Q_{-j} S K_{-j}^{(2)})
+\frac{2\sigma_\beta^2}{n}\operatorname{tr}(D\,zz^\top S K_{-j}^{(2)}).
\]
Because $z\sim\mathcal{N}(0,\lambda_j I_n)$ is independent of $X_{-j}$, taking conditional expectation over $z$ yields $\mathbb{E}[D\mid X_{-j}]=-\tfrac{\lambda_j}{n}\Phi_T$ and $\mathbb{E}[z^\top Sz\mid X_{-j}]=\lambda_j\operatorname{tr}S$.
For the quartic term, expanding $D$ and applying Isserlis' theorem with $U=A_{-j}^b$ and $V=SK_{-j}^{(2)}A_{-j}^a$ (using $\operatorname{tr}(UV^\top)=\operatorname{tr}(UV)$ by cyclic invariance and symmetry of $A_{-j},S,K_{-j}^{(2)}$) yields
\[
\mathbb{E}\bigl[\operatorname{tr}(D\,zz^\top S K_{-j}^{(2)})\mid X_{-j}\bigr]
=-\frac{\lambda_j^2}{n}\Bigl[\sum_{a+b\le T-2}\operatorname{tr}(A_{-j}^b)\operatorname{tr}(A_{-j}^a S K_{-j}^{(2)})+2\operatorname{tr}(\Phi_T S K_{-j}^{(2)})\Bigr].
\]
Collecting powers of $\lambda_j$ and splitting $Q_{-j}=\sigma_\beta^2 N_{-j}+\sigma^2 I_n$ gives $\partial_{p_j}\mathbb{E}[\ell_T\mathbf{1}_{\mathcal{A}}]\vert_{p_j=0}=\lambda_j C_1^{(T)}[\mathcal{A}]-\lambda_j^2 C_2^{(T)}[\mathcal{A}]$ with $C_1^{(T)}=C_{1,\mathrm{bias}}^{(T)}+C_{1,\mathrm{var}}^{(T)}$, where
\begin{align*}
C_{1,\mathrm{bias}}^{(T)}[\mathcal{A}]&=\frac{2\sigma_\beta^2}{n}\,\mathbb{E}\Bigl[\Bigl(\operatorname{tr}(\Phi_T K_{-j}^\Sigma)-\frac1n\operatorname{tr}(\Phi_T N_{-j} S K_{-j}^{(2)})\Bigr)\mathbf{1}_{\mathcal{A}}\Bigr],\\
C_{1,\mathrm{var}}^{(T)}[\mathcal{A}]&=-\frac{2\sigma^2}{n^2}\,\mathbb{E}\bigl[\operatorname{tr}(\Phi_T S K_{-j}^{(2)})\,\mathbf{1}_{\mathcal{A}}\bigr],\\
C_2^{(T)}[\mathcal{A}]&=\frac{2\sigma_\beta^2}{n}\,\mathbb{E}\bigl[\operatorname{tr}S\,\mathbf{1}_{\mathcal{A}}\bigr]
+\frac{2\sigma_\beta^2}{n^2}\,\mathbb{E}\Bigl[\Bigl(\sum_{a+b\le T-2}\operatorname{tr}(A_{-j}^b)\operatorname{tr}(A_{-j}^a S K_{-j}^{(2)})+2\operatorname{tr}(\Phi_T S K_{-j}^{(2)})\Bigr)\mathbf{1}_{\mathcal{A}}\Bigr].
\end{align*}
None of the integrands depend on $\lambda_j$.
At $T=2$ ($\Phi_2=I_n$, $S=2I_n-K_{-j}$, $\mathcal{A}=\Omega$), direct evaluation of the Gaussian sixth-order moments gives the closed form (with $s=\sum_{m\ne j}u_m$, $q=\sum_{m\ne j}\lambda_m u_m$, $\tau'=\tau-\lambda_j$, $\xi_m=2n-s-(n+1)u_m$, $\eta_m=2n-s-(n+3)u_m$):
\begin{align*}
C_1^{(2)}&=\frac{2\sigma_\beta^2}{n}\sum_{m\ne j}\lambda_m u_m\Bigl[1-\frac{(n+2)u_m\eta_m}{n^2}\Bigr]
-\frac{2}{n^3}\sum_{m\ne j}u_m^2\Bigl[\sigma_\beta^2\bigl((\tau'-\lambda_m)\xi_m-(n+1)(q-\lambda_m u_m)\bigr)+\sigma^2\xi_m\Bigr],\\
C_2^{(2)}&=2\sigma_\beta^2\Bigl(2-\frac{s}{n}\Bigr)+\frac{2\sigma_\beta^2(n+2)}{n^3}\sum_{m\ne j}u_m^2\xi_m. \tag*{$\square$}
\end{align*}

\subsection{Proof of Theorem~\ref{thm:reversal} and Unconditional Divergence}

\begin{lemma}[Unconditional divergence]
\label{lem:uncond-div}
For any diagonal $P\ge 0$ with $P\ne 0$, $\liminf_{T\to\infty}\mathcal{L}_T(P)=+\infty$.
\end{lemma}
\emph{Proof.}
The event $\{\lambda_{\max}(K)>2\}$ has positive probability because $K(tX)=t^2 K(X)$ and $\{X:K(X)\ne 0\}$ is nonempty open.
On this event, let $(\kappa,v)$ be an eigenpair of $K$ with $\kappa>2$; then $S_T v=\frac{1-(1-\kappa)^T}{\kappa}v$ grows geometrically in $T$, while $PX^\top v\ne 0$ and $\langle v,y\rangle\ne 0$ a.s., so $\ell_T(P;X)\to\infty$ a.s.\ on $\{\lambda_{\max}(K)>2\}$.
By Fatou's lemma, $\liminf_{T\to\infty}\mathcal{L}_T(P)=+\infty$. \hfill$\square$

All $T\to\infty$ limits are therefore taken on the contraction event $\mathcal{S}_\delta=\{\lVert K_{-j}\rVert\le 2-\delta\}$.

\paragraph{Part 1 (Short loops).}
Setting $P_{-j}=\gamma\bar P$ with $\gamma>0$, every integrand in $C_1^{(T)}$ and $C_2^{(T)}$ is a polynomial in $\gamma$ with integrable coefficients.
Expanding $\Phi_T=\binom{T}{2}I_n+O(\gamma)$, $S=TI_n+O(\gamma)$, $K_{-j}^\Sigma=\gamma\bar K^\Sigma$, and $K_{-j}^{(2)}=\gamma^2\bar K^{(2)}$ gives
$C_1^{(T)}=\frac{2\sigma_\beta^2}{n}\binom{T}{2}\gamma\,\mathbb{E}[\operatorname{tr}\bar K^\Sigma]+O(\gamma^2)=\frac{\sigma_\beta^2 T(T-1)}{n}\bar q\gamma+O(\gamma^2)>0$ and $C_2^{(T)}=2\sigma_\beta^2 T+O(\gamma)>0$.
Hence $\partial_{p_j}\mathcal{L}_T\vert_{p_j=0}>0$ iff $\lambda_j<C_1^{(T)}/C_2^{(T)}$, so $p_j=0$ satisfies the $j$-th KKT condition under $p_j\ge 0$.

\paragraph{Part 2 (Long loops and sign reversal).}
Let $K=K_{-j}=\tfrac1n BB^\top$ with $B=X_{\mathcal{J}}P_{\mathcal{J}}^{1/2}=G U_{\mathcal{J}}^{1/2}$, where $U_{\mathcal{J}}=\mathrm{diag}(u_m)_{m\in\mathcal{J}}$ and $G\in\mathbb{R}^{n\times k}$ has i.i.d.\ $\mathcal{N}(0,1)$ entries, and let $\Pi$ be the orthogonal projection onto $\mathrm{range}(K)=\mathrm{range}(X_{\mathcal{J}})$.
Set $u_{\min}=\min_{m\in\mathcal{J}}u_m$, $p_{\max}=\max_{m\in\mathcal{J}}p_m$, and let $\mu_{\min}(K)$ denote the smallest nonzero eigenvalue of $K$.
Since $K_{-j}^\Sigma=\Pi K_{-j}^\Sigma\Pi$ and $K_{-j}^{(2)}=\Pi K_{-j}^{(2)}\Pi$, $C_1^{(T)}$ depends on $\Phi_T$ and $S$ only through the nonzero eigenvalues $\kappa_i\in(0,2-\delta]$ of $K$.
On $\mathcal{S}_\delta$, the scalar functions $s_T(\kappa)=(1-(1-\kappa)^T)/\kappa$ and $\phi_T(1-\kappa)=\sum_{r=0}^{T-2}(r+1)(1-\kappa)^r$ satisfy $s_T(\kappa)\to\kappa^{-1}$, $\phi_T(1-\kappa)\to\kappa^{-2}$, $\lvert s_T(\kappa)\rvert\le\min(T,2/\kappa)$, and $\lvert\phi_T(1-\kappa)\rvert\le\min(\kappa^{-2}+\delta^{-2},\,T(\kappa^{-1}+\delta^{-1}))$.
By standard Wishart negative-moment bounds, $\mathbb{E}[\mu_{\min}(K)^{-a}]<\infty$ iff $\lvert n-k\rvert+1>2a$, so $\mathbb{E}[\mu_{\min}(K)^{-1}]<\infty$ when $k\le n-2$ and $\mathbb{E}[\mu_{\min}(K)^{-2}]<\infty$ when $k\le n-4$ or $k\ge n+4$.

When $k\le n-2$, $K$ has an $(n-k)$-dimensional nullspace on which $s_T(0)=T$.
Dividing by $T$ and applying dominated convergence with the integrable envelope $c(\mu_{\min}^{-1}+1)$ gives $C_1^{(T)}[\mathcal{A}]/T\to 0$ and
\[
\lim_{T\to\infty}\frac{C_2^{(T)}[\mathcal{A}]}{T}=\frac{2\sigma_\beta^2(n-k)}{n}\,\mathbb{E}\Bigl[\Bigl(1+\frac1n\operatorname{tr}(K^{+2}K_{-j}^{(2)})\Bigr)\mathbf{1}_{\mathcal{A}}\Bigr]=:c_\star>0,
\]
whence $\partial_{p_j}\mathbb{E}[\ell_T\mathbf{1}_{\mathcal{A}}]\vert_{p_j=0}=-c_\star\lambda_j^2 T+o(T)$.

When $k\le n-4$ or $k\ge n+4$, dominated convergence with envelope $c\lVert Q_{-j}\rVert(\mu_{\min}(K)^{-2}+1)$ gives a finite limit $C_1^{(T)}[\mathcal{A}]\to C_1^{(\infty)}[\mathcal{A}]$.
Splitting $N_{-j}=N_{\mathcal{J}}+N_{\mathrm{in}}$ (where $N_{\mathrm{in}}=\sum_{m\notin\mathcal{J}\cup\{j\}}z_m z_m^\top$ is independent of $X_{\mathcal{J}}$ with $\mathbb{E}[N_{\mathrm{in}}]=\tau_{\mathrm{in}}I_n$) and letting $\sigma_{\mathrm{eff}}^2=\sigma^2+\sigma_\beta^2\tau_{\mathrm{in}}$, we obtain for any $\mathcal{A}$ measurable with respect to $X_{\mathcal{J}}$:
\[
C_1^{(\infty)}[\mathcal{A}]=\frac{2\sigma_\beta^2}{n}\,\mathbb{E}[b_{\mathcal{J}}\mathbf{1}_{\mathcal{A}}]-\frac{2\sigma_{\mathrm{eff}}^2}{n^2}\,\mathbb{E}\bigl[\operatorname{tr}(K^{+3}K_{-j}^{(2)})\mathbf{1}_{\mathcal{A}}\bigr],
\]
where $b_{\mathcal{J}}=\operatorname{tr}(M\Pi_B P_{\mathcal{J}}^{-1}\Pi_B^\perp U_{\mathcal{J}}\Pi_B)$ with $M=\tfrac1n B^\top K^{+2}B$, $\Pi_B=B^\top(BB^\top)^+B$, and $\Pi_B^\perp=I_k-\Pi_B$.
When $k\le n-4$, $\Pi_B=I_k$ a.s.\ so $b_{\mathcal{J}}=0$; when $k\ge n+4$ and the entries $p_i$ are equal on $\mathcal{J}$, $\Pi_B P_{\mathcal{J}}^{-1}\Pi_B^\perp=0$ so again $b_{\mathcal{J}}=0$.
In both cases $\operatorname{tr}(K^{+3}K_{-j}^{(2)})\ge u_{\min}\operatorname{tr}K^{+2}>0$ implies $C_1^{(\infty)}[\mathcal{A}]<0$.
Finally, on $\mathcal{A}_1=\{\lVert K_{-j}\rVert\le\rho_0,\ \lVert X_{\mathcal{J}}X_{\mathcal{J}}^\top\rVert\le M_0\}$ ($\rho_0\le 1$, $\Pr(\mathcal{A}_1)>0$), bounding $\phi_{T_0}(1-\kappa)\ge\binom{T_0}{2}(1-\frac{2(T_0-2)}{3}\rho_0)$ and $\mathbb{E}[\lVert N_{\mathrm{in}}\rVert]\le n\tau_{\mathrm{in}}$ yields the explicit small-step inequality
\[
\sigma_\beta^2\Bigl(1-\frac{2(T_0-2)}{3}\rho_0\Bigr)>\frac{T_0 p_{\max}}{n}\bigl(\sigma_\beta^2(M_0+n\tau_{\mathrm{in}})+\sigma^2\bigr)\implies C_1^{(T_0)}[\mathcal{A}_1]>0.
\]
Since $C_1^{(T_0)}[\mathcal{A}_1]>0$ and $C_1^{(T)}[\mathcal{A}_1]\to C_1^{(\infty)}[\mathcal{A}_1]<0$, $C_1^{(T)}[\mathcal{A}_1]$ changes sign at least once. \hfill$\square$

\paragraph{Proof of Corollary~\ref{cor:spiked}.}
\emph{Part 1 (Strict local minimum).}
On the head-only subspace $P=\mathrm{diag}(p_H,0)$, the matrices $K$, $K^\Sigma$, and $K^{(2)}$ depend only on $X_H$, while $X_T$ enters Eq.~\eqref{eq:app-trace} linearly through $Q=\sigma_\beta^2(X_H X_H^\top+X_T X_T^\top)+\sigma^2 I_n$ with $\mathbb{E}[X_T X_T^\top]=\tau_{\mathrm{tail}}I_n$.
Hence $f(u)=\mathcal{L}_2(\mathrm{diag}(u I_r,0))$ and the $r\times r$ head Hessian $H_{HH}(P_0)$ depend only on $(n,r,\sigma^2,\sigma_\beta^2,\tau_{\mathrm{tail}})$, not on $\lambda_L$.
Because $f$ is a coercive quartic with $f'(0)<0$, a global minimizer $u^\star(2)>0$ exists with $f'(u^\star(2))=0$; by permutation symmetry within $\{1,\dots,r\}$, $\partial_{p_i}\mathcal{L}_2(P_0)=0$ for all $i\le r$, and $H_{HH}(P_0)=(a-b)I_r+b\mathbf{1}\mathbf{1}^\top$ has distinct eigenvalues $\mu_{\mathrm{sym}}=a+(r-1)b=\tfrac1r f''(u^\star(2))$ and $\mu_{\mathrm{diff}}=a-b$.

Substituting $\lambda_m=1$, $u_m=u=u^\star(2)$, $s=q=ru$, $\xi=2n-(n+r+1)u$, $\eta=2n-(n+r+3)u$, and $\tau'-\lambda_m=r-1+\tau_{\mathrm{tail}}-\lambda_L$ into the $T=2$ closed form of Appendix~\ref{app:proofs} yields the exact quadratic $\partial_{p_j}\mathcal{L}_2(P_0)=\lambda_L\bar C_1-\lambda_L^2\bar C_2$ for every $j>r$, where
\begin{align*}
\bar C_1&=\frac{2\sigma_\beta^2 ru}{n}\Bigl[1-\frac{(n+2)u\eta}{n^2}\Bigr]-\frac{2ru^2}{n^3}\Bigl[\bigl(\sigma^2+\sigma_\beta^2(r-1+\tau_{\mathrm{tail}})\bigr)\xi-\sigma_\beta^2(n+1)(r-1)u\Bigr],\\
\bar C_2&=2\sigma_\beta^2\Bigl(2-\frac{ru}{n}\Bigr)+\frac{2\sigma_\beta^2(n+1)ru^2\xi}{n^3}.
\end{align*}
Let $\bar\lambda=\bar C_1/\bar C_2$ if $\bar C_2>0$ and $\bar\lambda=\infty$ otherwise.
When $\bar C_1>0$ and $\lambda_L\in(0,\bar\lambda)$, every tail coordinate satisfies $g_T:=\partial_{p_j}\mathcal{L}_2(P_0)>0$.
For any feasible perturbation $\delta=(\delta_H,\delta_T)$ with $\delta_T\ge 0$, Taylor expansion around $P_0$ gives
\[
\mathcal{L}_2(P_0+\delta)-\mathcal{L}_2(P_0)=g_T\lVert\delta_T\rVert_1+\tfrac12\delta_H^\top H_{HH}\delta_H+\delta_H^\top H_{HT}\delta_T+\tfrac12\delta_T^\top H_{TT}\delta_T+o(\lVert\delta\rVert^2).
\]
When $\mu_{\min}:=\min(\mu_{\mathrm{sym}},\mu_{\mathrm{diff}})>0$, applying Young's inequality $\lvert\delta_H^\top H_{HT}\delta_T\rvert\le\tfrac{\mu_{\min}}{4}\lVert\delta_H\rVert^2+\tfrac{C}{\mu_{\min}}\lVert\delta_T\rVert_1^2$ shows that $\mathcal{L}_2(P_0+\delta)-\mathcal{L}_2(P_0)\ge\tfrac{g_T}{2}\lVert\delta_T\rVert_1+\tfrac{\mu_{\min}}{4}\lVert\delta_H\rVert^2>0$ for all sufficiently small nonzero $\delta$ with $\delta_T\ge 0$, so $P_0$ is a strict local minimum on nonnegative diagonal $\{P\ge 0\}$ whenever $d-r>\tau_{\mathrm{tail}}/\bar\lambda$.

\emph{Proportional-limit analytic verification.} Let $n,r\to\infty$ with $r/n\to\gamma\in(0,1]$ and $\eta_n=\sigma_{\mathrm{eff}}^2/(n\sigma_\beta^2)\to 0$.
Writing $M_H=\tfrac1n X_H X_H^\top$, its Marchenko--Pastur moments converge to $m_1=\gamma$, $m_2=\gamma+\gamma^2$, $m_3=\gamma+3\gamma^2+\gamma^3$, and $m_4=\gamma+6\gamma^2+6\gamma^3+\gamma^4$, so the normalized head risk $F_n(u)=\mathcal{L}_2(\mathrm{diag}(u I_r,0))/(r\sigma_\beta^2)$ converges coefficient-wise to the quartic $F(u)=1-\tfrac{2}{\gamma}(2um_1-u^2 m_2)+\tfrac{1}{\gamma}(4u^2 m_2-4u^3 m_3+u^4 m_4)$ with derivative
\[
F'(u)=4\bigl((1+\gamma)u-1\bigr)\Bigl(\bigl(1-(1+\gamma)u\bigr)^2+3\gamma u^2\Bigr).
\]
Because the second factor is strictly positive on $\mathbb{R}$, $u^\star=1/(1+\gamma)$ is the unique real critical point and global minimizer of $F$, giving $\mu_{\mathrm{sym}}/\sigma_\beta^2=F_n''(u^\star(2))\to F''(u^\star)=12\gamma/(1+\gamma)>0$.
Substituting $u^\star=1/(1+\gamma)$ into $\bar C_1$ yields $\bar C_1/(2\sigma_\beta^2)\to\gamma u^\star[(1-(1+\gamma)u^\star)^2+\gamma(u^\star)^2]=\gamma^2/(1+\gamma)^3>0$.
For $\mu_{\mathrm{diff}}$, perturbing $P_H(t)=u^\star I_r+t D$ along $D=\mathrm{diag}(1,-1,0,\dots,0)/\sqrt{2}$ gives $E=\tfrac1n X_H D X_H^\top$, $F_D=\tfrac1n X_H D^2 X_H^\top$, and $\mu_{\mathrm{diff}}/\sigma_\beta^2=2\,\mathbb{E}[2\operatorname{tr}(E^2)+\operatorname{tr}(S_0^2 M_H F_D)-4u^\star\operatorname{tr}(S_0 M_H E^2)+(u^\star)^2\operatorname{tr}(E M_H E M_H)]+O(\eta_n)$ with $S_0=2I_n-u^\star M_H$; evaluating the rank-1 self-interaction moments $a_1=m_1+1$, $a_2=m_2+2m_1+1$, $a_3=m_3+2m_2+m_1^2+3m_1+1$ at $u^\star=1/(1+\gamma)$ in the proportional limit yields $\mu_{\mathrm{diff}}/\sigma_\beta^2\to 2\gamma(\gamma^2+\gamma+4)/(1+\gamma)^2>0$.
By continuity of these polynomial limits in $(1/n,\eta_n)$, $\bar C_1,\mu_{\mathrm{sym}},\mu_{\mathrm{diff}}>0$ hold analytically for all sufficiently large $n$ and small $\eta_n$.
At finite $n=20$ ($\tau_{\mathrm{tail}}=0.5$, $\sigma=0.5$, $\sigma_\beta^2=1/(r+\tau_{\mathrm{tail}})$), direct evaluation also verifies $\bar C_1,\mu_{\mathrm{sym}},\mu_{\mathrm{diff}}>0$ across $r\in\{5,10,15,18,19,20\}$ (at $r=19$: $u^\star=0.4630$, $\bar C_1=0.00442$, $\bar\lambda=0.0241$, $\mu_{\mathrm{sym}}=0.240$, $\mu_{\mathrm{diff}}=0.157$).

\emph{Part 2 (Limiting risk separation).}
Here $\mathcal{L}_\infty(P)=\mathbb{E}[\ell_\infty(P;X)]$ denotes the risk of the limit estimator $\hat\beta_\infty=PX^\top(XPX^\top)^+y$, which is invariant under $P\mapsto cP$ ($c>0$).
For $P^\ast(1)$ in Eq.~\eqref{eq:p1} with $\tau=r+\tau_{\mathrm{tail}}$, the head weight is $p_H=\frac{n}{n+1+\tau+\nu}$ and the tail weight satisfies $p_T=\frac{n}{(n+1)\lambda_L+\tau+\nu}\to p_T^\infty=\frac{n}{\tau+\nu}$ as $m:=d-r\to\infty$.
Coupling $W_m:=X_T X_T^\top=\frac{\tau_{\mathrm{tail}}}{m}\sum_{k=1}^m g_k g_k^\top$ on one i.i.d.\ sequence $g_k\sim\mathcal{N}(0,I_n)$ gives $W_m\to\tau_{\mathrm{tail}}I_n$ a.s.\ by the strong law of large numbers.
Setting $A=X_H$, $M=p_H A A^\top+p_T W_m$, $H=p_H A^\top M^{-1}A$, and $R=p_T X_T^\top M^{-1}X_T$, block-diagonality of $\Sigma$ decomposes the conditional risk as
\[
\begin{aligned}
\ell_\infty={}&\sigma_\beta^2\lVert H-I_r\rVert_F^2+p_H^2\operatorname{tr}\!\bigl(A^\top M^{-1}(\sigma_\beta^2 W_m+\sigma^2 I_n)M^{-1}A\bigr)\\
&+\sigma_\beta^2\bigl[\tau_{\mathrm{tail}}-\lambda_L(2\operatorname{tr}R-\operatorname{tr}R^2)\bigr]+\lambda_L p_T^2\operatorname{tr}\!\bigl(M^{-1}(\sigma_\beta^2 AA^\top+\sigma^2 I_n)M^{-1}W_m\bigr).
\end{aligned}
\]
As $m\to\infty$, $p_H A^\top M^{-1}\to A^\top(A A^\top+\kappa I_n)^{-1}$ with $\kappa=\frac{p_T^\infty}{p_H}\tau_{\mathrm{tail}}=\tau_{\mathrm{tail}}\frac{n+1+\tau+\nu}{\tau+\nu}\ge\tau_{\mathrm{tail}}$, so the head term converges a.s.\ to the ridge risk $\sum_{i=1}^r(\sigma_\beta^2\kappa^2+\sigma_{\mathrm{eff}}^2 s_i)/(s_i+\kappa)^2$ (where $s_i$ are the eigenvalues of $A^\top A$), while the tail term converges a.s.\ to $\sigma_\beta^2\tau_{\mathrm{tail}}$ since $\lambda_L\to 0$ and $0\preceq R\preceq I_m$ with $\operatorname{tr}R\le n$.
For uniform integrability across all $r\le n$, using $0\preceq H,R\preceq I$, $p_H M^{-1/2}AA^\top M^{-1/2}\preceq I$, and $M\succeq p_T W_m$ gives $\ell_\infty\le c\,(1+\lambda_{\min}(W_m)^{-1})$; for $m\ge n+4$, $\sup_m\mathbb{E}[\lambda_{\min}(W_m)^{-2}]\le\sup_m\mathbb{E}[\operatorname{tr}W_m^{-2}]<\infty$ by inverse-Wishart second moments, so $\ell_\infty$ is uniformly $L^2$-bounded and expectation commutes with the limit.
Using $s_i/(s_i+\kappa)^2\le 1/(4\kappa)\le 1/(4\tau_{\mathrm{tail}})$ yields $\lim_{m\to\infty}\mathcal{L}_\infty(cP^\ast(1))\le\sigma_\beta^2\tau_{\mathrm{tail}}+r(\sigma_\beta^2+\sigma_{\mathrm{eff}}^2/(4\tau_{\mathrm{tail}}))<\infty$ for all $r\le n$.
Conversely, $P_0$ has support $S=\{1,\dots,r\}$ with $\tau_{S^c}=\tau_{\mathrm{tail}}$, so Proposition~\ref{prop:cutoff} gives $\mathcal{L}_\infty(P_0)=\sigma_\beta^2\tau_{\mathrm{tail}}+\sigma_{\mathrm{eff}}^2\frac{r}{n-r-1}$ for $r\le n-2$ and $+\infty$ at $r\in\{n-1,n\}$. \hfill$\square$

\subsection{Proof of Proposition~\ref{prop:cutoff}}

Let $B=X_S P_S^{1/2}\in\mathbb{R}^{n\times k}$, which has full column rank $k\le n$ almost surely.
Then on support $S$, $\hat\beta_{\infty,S}=P_S X_S^\top(X_S P_S X_S^\top)^+ y=P_S^{1/2}B^+ y=P_S^{1/2}(B^\top B)^{-1}B^\top y=(X_S^\top X_S)^{-1}X_S^\top y$, which is ordinary least squares on $S$ independently of $P_S$, while $\hat\beta_{\infty,S^c}=0$.
Write $y=X_S\beta_S+\eta$, where $\eta=X_{S^c}\beta_{S^c}+\varepsilon$ is independent of $X_S$, uncorrelated with $\beta_S$, and satisfies $\mathbb{E}[\eta\eta^\top]=\sigma_{\mathrm{eff}}^2 I_n$ with $\sigma_{\mathrm{eff}}^2=\sigma^2+\sigma_\beta^2\tau_{S^c}$.
The excluded coordinates contribute $\sigma_\beta^2\tau_{S^c}$, while the OLS error $\hat\beta_{\infty,S}-\beta_S=(X_S^\top X_S)^{-1}X_S^\top\eta$ contributes $\sigma_{\mathrm{eff}}^2\,\mathbb{E}[\operatorname{tr}(\Sigma_S(X_S^\top X_S)^{-1})]$.
Since $X_S^\top X_S\sim\mathcal{W}_k(n,\Sigma_S)$, the inverse-Wishart expectation is $\mathbb{E}[(X_S^\top X_S)^{-1}]=\Sigma_S^{-1}/(n-k-1)$ for $k\le n-2$ and diverges for $k\in\{n-1,n\}$, yielding Eq.~\eqref{eq:cutoff}. \hfill$\square$

\subsection{Proof of Proposition~\ref{prop:full}}

\paragraph{(a) One loop.}
At $T=1$, $G_1=\tfrac1n PX^\top$ and $G_1 X=P\hat S$.
By Isserlis' theorem, $\mathbb{E}[\hat S^2]=(1+\tfrac1n)\Sigma^2+\tfrac{\tau}{n}\Sigma$.
Averaging $\ell_1(P;X)$ over $X$ gives $\mathcal{L}_1(P)=\sigma_\beta^2\tau-2\sigma_\beta^2\operatorname{tr}(\Sigma P\Sigma)+\operatorname{tr}(P^\top\Sigma P\Delta)$, where $\Delta=\sigma_\beta^2\mathbb{E}[\hat S^2]+\tfrac{\sigma^2}{n}\Sigma=\mathrm{diag}(\delta_m)$ is diagonal with $\delta_m=\lambda_m[\sigma_\beta^2\lambda_m(1+\tfrac1n)+\tfrac{\sigma_\beta^2\tau+\sigma^2}{n}]>0$.
Hence
\[
\mathcal{L}_1(P)=\sigma_\beta^2\tau+\sum_{i=1}^d\bigl[-2\sigma_\beta^2\lambda_i^2 P_{ii}+\lambda_i\delta_i P_{ii}^2\bigr]+\sum_{i\ne m}\lambda_i\delta_m P_{im}^2,
\]
a separable strictly convex quadratic on $\mathbb{R}^{d\times d}$ whose unique global minimizer is the diagonal $P^\ast(1)$ of Eq.~\eqref{eq:p1}.

\paragraph{(b) Invariance.}
For any sign vector $s\in\{\pm 1\}^d$ and $D_s=\mathrm{diag}(s)$, the transformation $(X,x_q,\beta,\varepsilon)\mapsto(XD_s,D_s x_q,D_s\beta,\varepsilon)$ preserves the joint data distribution because $\Sigma$ is diagonal, leaves $y$ and $x_q^\top\beta$ unchanged, and maps $\hat y_T(P)$ to $\hat y_T(D_s P D_s)$.
Thus $\mathcal{L}_T(P)=\mathcal{L}_T(D_s P D_s)$ for all $P\in\mathbb{R}^{d\times d}$.
Differentiating gives $\nabla\mathcal{L}_T(P)=D_s\nabla\mathcal{L}_T(D_s P D_s)D_s$.
For any diagonal $P$, $D_s P D_s=P$, so choosing $s_i=1,s_j=-1$ forces $(\nabla\mathcal{L}_T(P))_{ij}=0$ for all $i\ne j$.
By uniqueness of solutions to the locally Lipschitz polynomial ODE $\dot P=-\nabla\mathcal{L}_T(P)$, the diagonal subspace is invariant under gradient flow, and along it $\partial\mathcal{L}_T/\partial P_{jj}$ agrees with Eq.~\eqref{eq:margin}.

\paragraph{(c) Noise decomposition.}
Let $a^\top=x_q^\top PX^\top(XPX^\top)^{-1}$ and $\Pi=PX^\top(XPX^\top)^{-1}X$, which satisfies $\Pi^2=\Pi$ and $a^\top X=x_q^\top\Pi$.
Then $\hat y_\infty-x_q^\top\beta=-x_q^\top(I_d-\Pi)\beta+a^\top\varepsilon$.
Conditioning on $(X,x_q)$ and averaging over independent zero-mean $(\beta,\varepsilon)$ separates the risk into $\mathcal{L}_\infty(P;\sigma^2)=\mathcal{L}_\infty(P;0)+\sigma^2 V(P)$ with $V(P)=\mathbb{E}[\lVert a\rVert_2^2]$.
When $P$ prunes $S^c$ with $\lvert S\rvert=k\ge n$, $a^\top=x_{q,S}^\top P_{SS}X_S^\top(X_S P_{SS}X_S^\top)^{-1}$ depends only on $(X_S,x_{q,S})$, and writing $y=X_S\beta_S+X_{S^c}\beta_{S^c}+\varepsilon$ gives
$\hat y_\infty-x_q^\top\beta=-x_{q,S}^\top(I_k-\Pi_S)\beta_S+(a^\top X_{S^c}-x_{q,S^c}^\top)\beta_{S^c}+a^\top\varepsilon$.
Because $(X_{S^c},x_{q,S^c})$ is independent of $(X_S,x_{q,S})$ with $\mathbb{E}[X_{S^c}X_{S^c}^\top]=\tau_{S^c}I_n$ and $\mathbb{E}[\lVert x_{q,S^c}\rVert^2]=\tau_{S^c}$, averaging over $(X_{S^c},x_{q,S^c},\beta,\varepsilon)$ yields
\[
\mathcal{L}_\infty(P;\sigma^2)=\sigma_\beta^2 B_S+\sigma_\beta^2\tau_{S^c}+(\sigma^2+\sigma_\beta^2\tau_{S^c})V_S,
\]
where $B_S=\mathbb{E}[\operatorname{tr}(\Sigma_S(I_k-\Pi_S)(I_k-\Pi_S)^\top)]\ge 0$ and $V_S=V(P)$.
At $k=n$, $a^\top=x_{q,S}^\top X_S^{-1}$, so $V_S=\mathbb{E}[\operatorname{tr}(\Sigma_S(X_S^\top X_S)^{-1})]=+\infty$ by the Wishart negative-moment divergence at $\lvert n-k\rvert+1=1$.
Comparing the coefficient of $V_S$ at $\sigma>0$ versus $\sigma=0$ gives the exact amplification ratio $1+\sigma^2/(\sigma_\beta^2\tau_{S^c})$. \hfill$\square$

\section{Experimental Details and Deep-Loop Convergence Summary}
\label{app:details}

\paragraph{Linear models (Sections~\ref{sec:theory}--\ref{sec:attention}).}
Diagonal preconditioners ($d=100$, $\sigma=0.5$, $\sigma_\beta^2=1/\tau$) are trained with Adam on fresh context draws $X$ using exact analytical expectations over $(\beta,\varepsilon)$ across 5 seeds (Figs.~\ref{fig:spectral-sharpening}--\ref{fig:tradeoff}).
Full-matrix linear attention (Table~\ref{tab:attn}) parameterizes $P=W_K^\top W_Q\in\mathbb{R}^{100\times 100}$ and is trained with Adam on the same task ($n_{\mathrm{train}}=20$, $\sigma=0.5$) across 5 seeds.

\paragraph{Nonlinear Softmax Transformers (Sections~\ref{sec:softmax}--\ref{sec:real}).}
Both regression (Sec.~\ref{sec:softmax}) and classification (Sec.~\ref{sec:real}) use a single weight-tied Transformer block with width $d_{\mathrm{model}}=128$, 4 attention heads, GELU MLP expansion $2\times$, RMSNorm, and AdamW ($\mathrm{lr}=4\times 10^{-4}$ with linear warmup and cosine decay, weight decay $10^{-4}$, gradient clipping $1.0$, batch size 128) across 3 seeds.
For real-world multi-class ICL (Sec.~\ref{sec:real}), each 4-way episode samples 4 distinct classes with random label permutation and $n=16$ context examples (4 per class); features are projected to $d=64$ and unit-RMS normalized. Specifically, CIFAR-100 uses frozen ImageNet ResNet-18 features projected via PCA with a disjoint unseen-class split (60 training classes / 40 test classes); Fashion-MNIST uses 64-dimensional PCA pixel features with the standard train/test split; and 20 Newsgroups uses TF-IDF with 64-dimensional TruncatedSVD embeddings on a disjoint unseen-topic split (12 training topics / 8 test topics).
Standard configurations train for 2,500 steps; CIFAR-100 0\%-flip $\mathrm{Unif}[1,16]$ trains for 4,500 steps, and the remaining deep-loop configurations in Table~\ref{tab:app-deep} use a 600-step $T=4$ depth warmup ($\mathrm{lr}=3\times 10^{-4}$, 4,500 total steps), achieving 3/3 convergence across every configuration with no excluded runs.

\begin{figure}[ht]
\centering
\includegraphics[width=0.68\textwidth]{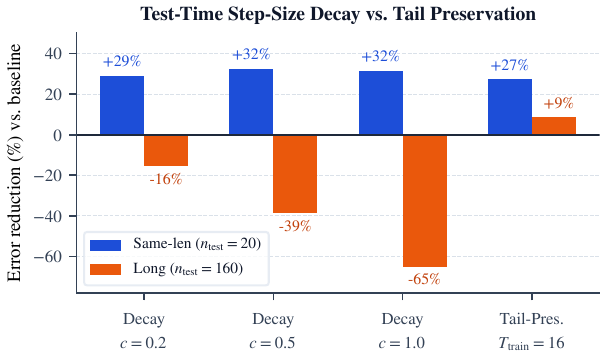}
\caption{\textbf{Test-time step-size decay trades same-length gains for long-context losses (Sec.~\ref{sec:tradeoff}).}
Error reduction against the $T_{\mathrm{train}}=4$ baseline for scalar step decay $\eta_t=1/(1+c\,t)$ ($t=0,\dots,T-1$) with $c\in\{0.2,0.5,1.0\}$ applied at test time to the same $P$, versus tail-preserving $T_{\mathrm{train}}=16$ (mean over 5 seeds). Blue bars use $n_{\mathrm{test}}=20$, $T_{\mathrm{test}}=64$; orange bars use $n_{\mathrm{test}}=160$ at best depth.}
\label{fig:app-step-decay}
\end{figure}

\begin{table}[ht]
\caption{\textbf{Extended 4,500-step deep-loop summary on real-world multi-class ICL (Sec.~\ref{sec:real}, 3/3 seeds converged per row).} Pretraining uses either original labels (0\% flip) or 20\% random context label flips. We report mean accuracy and Label Sensitivity $J$ across all 3 seeds at matched depth ($T_{\mathrm{ref}}=8$ for $T_{\mathrm{train}}=8$, else $4$) versus $T_{\mathrm{test}}=64$ under 0\% or 25\% test label flips.}
\label{tab:app-deep}
\centering\small
\begin{tabular}{@{}llcccc@{}}
\toprule
Dataset & Pretraining & 0\% flip ($T_{\mathrm{ref}}$) & 25\% flip ($T_{\mathrm{ref}}$) & 25\% flip ($T=64$) & $J(4)\to J(64)$\\
\midrule
CIFAR-100 & 0\% flip, $\mathrm{Unif}[1,16]$ & 78.9\% & 63.9\% & 45.9\% & $0.72\to 11.67$\\
CIFAR-100 & 0\% flip, $T_{\mathrm{train}}=8$ & 82.5\% & 72.1\% & 38.2\% & $0.39\to 12.88$\\
CIFAR-100 & 20\% flip, $T_{\mathrm{train}}=4$ & 82.5\% & 73.9\% & 21.5\% & $0.67\to 2.9{\times}10^{4}$\\
CIFAR-100 & 20\% flip, $T_{\mathrm{train}}=8$ & 82.2\% & 73.9\% & 34.1\% & $0.55\to 548.2$\\
CIFAR-100 & 20\% flip, $\mathrm{Unif}[1,16]$ & 81.9\% & 73.0\% & 67.3\% & $0.66\to 1.53$\\
\midrule
20 Newsgroups & 0\% flip, $T_{\mathrm{train}}=8$ & 53.7\% & 44.4\% & 28.6\% & $0.61\to 1.1{\times}10^{4}$\\
20 Newsgroups & 0\% flip, $\mathrm{Unif}[1,16]$ & 52.3\% & 44.1\% & 37.3\% & $0.62\to 2.20$\\
20 Newsgroups & 20\% flip, $T_{\mathrm{train}}=4$ & 54.2\% & 46.0\% & 24.2\% & $0.72\to 53.6$\\
20 Newsgroups & 20\% flip, $T_{\mathrm{train}}=8$ & 54.6\% & 47.1\% & 23.9\% & $0.56\to 4.6{\times}10^{3}$\\
20 Newsgroups & 20\% flip, $\mathrm{Unif}[1,16]$ & 54.7\% & 46.0\% & 41.2\% & $0.68\to 2.17$\\
\bottomrule
\end{tabular}
\end{table}

\begin{table}[ht]
\caption{\textbf{Test error and label-noise variance across context lengths in softmax Transformers (Sec.~\ref{sec:softmax}, noiseless Input-Injected Post-Norm models trained for 4,000 steps, mean over 3 seeds).}
Frozen trained models evaluated on 256 fixed prompts with 32 independent label-noise draws per prompt ($\sigma=0.5$) across $n_{\mathrm{test}}\in\{10,20,40,60\}$. Per-prompt unbiased estimators $\widehat V_i=\tfrac{1}{31}\sum_{b=1}^{32}(\hat y_{q,i}^{(b)}-\hat\mu_i)^2$ and $\widehat M_i=(\hat\mu_i-x_{q,i}^\top\beta)^2-\widehat V_i/32$ satisfy $\widehat M_i+\widehat V_i=\text{MSE}_i$ identically (max numerical residual $4.5\times 10^{-8}$). Entries report endpoints from $T_{\mathrm{test}}=4$ to $64$ for total MSE, conditional mean error, $\operatorname{Var}_\varepsilon$, linearized $\sigma^2 J=0.25\,J$, and relative state update $\lVert h_{64}-h_{63}\rVert/\lVert h_{63}\rVert$. Across all 60 combinations ($T_{\mathrm{test}}\in\{4,8,16,32,64\}$), $\operatorname{Var}_\varepsilon/(\sigma^2 J)\in[0.923,1.007]$ (mean $0.969$).}
\label{tab:app-softmax-2d}
\centering\footnotesize\setlength{\tabcolsep}{2.8pt}
\begin{tabular}{@{}llccccc@{}}
\toprule
Training regime & $n_{\mathrm{test}}$ & Total MSE ($4{\to}64$) & Mean Err.\ ($4{\to}64$) & $\operatorname{Var}_\varepsilon$ ($4{\to}64$) & $\sigma^2 J$ ($4{\to}64$) & Step drift ($T{=}63$)\\
\midrule
Fixed $T_{\mathrm{train}}=4$ & 10 & $0.526\to 0.713$ & $0.352\to 0.439$ & $0.173\to 0.274$ & $0.175\to 0.281$ & $3.5\times 10^{-2}$\\
Fixed $T_{\mathrm{train}}=4$ & 20 & $0.362\to 0.398$ & $0.260\to 0.247$ & $0.102\to 0.151$ & $0.105\to 0.164$ & $3.4\times 10^{-3}$\\
Fixed $T_{\mathrm{train}}=4$ & 40 & $0.243\to 0.277$ & $0.189\to 0.204$ & $0.054\to 0.073$ & $0.053\to 0.074$ & $1.4\times 10^{-6}$\\
Fixed $T_{\mathrm{train}}=4$ & 60 & $0.225\to 0.234$ & $0.189\to 0.186$ & $0.036\to 0.048$ & $0.036\to 0.049$ & $9.3\times 10^{-7}$\\
\midrule
Fixed $T_{\mathrm{train}}=8$ & 10 & $0.520\to 0.536$ & $0.377\to 0.342$ & $0.144\to 0.194$ & $0.151\to 0.197$ & $2.4\times 10^{-3}$\\
Fixed $T_{\mathrm{train}}=8$ & 20 & $0.373\to 0.349$ & $0.291\to 0.239$ & $0.082\to 0.110$ & $0.088\to 0.116$ & $1.2\times 10^{-7}$\\
Fixed $T_{\mathrm{train}}=8$ & 40 & $0.265\to 0.233$ & $0.223\to 0.180$ & $0.042\to 0.053$ & $0.043\to 0.056$ & $1.8\times 10^{-7}$\\
Fixed $T_{\mathrm{train}}=8$ & 60 & $0.259\to 0.212$ & $0.231\to 0.177$ & $0.028\to 0.035$ & $0.029\to 0.037$ & $1.8\times 10^{-7}$\\
\midrule
Randomized $\mathrm{Unif}[1,16]$ & 10 & $0.523\to 0.522$ & $0.346\to 0.337$ & $0.177\to 0.185$ & $0.187\to 0.190$ & $3.7\times 10^{-3}$\\
Randomized $\mathrm{Unif}[1,16]$ & 20 & $0.354\to 0.345$ & $0.252\to 0.241$ & $0.102\to 0.104$ & $0.107\to 0.107$ & $8.8\times 10^{-6}$\\
Randomized $\mathrm{Unif}[1,16]$ & 40 & $0.237\to 0.229$ & $0.186\to 0.179$ & $0.052\to 0.050$ & $0.053\to 0.052$ & $1.1\times 10^{-7}$\\
Randomized $\mathrm{Unif}[1,16]$ & 60 & $0.222\to 0.212$ & $0.187\to 0.179$ & $0.035\to 0.034$ & $0.037\to 0.035$ & $1.1\times 10^{-7}$\\
\bottomrule
\end{tabular}
\end{table}

\begin{table}[ht]
\caption{\textbf{Per-prompt adaptive stopping baselines on real-data 4-way ICL (Sec.~\ref{sec:real}, 3 seeds, 256 test episodes per seed).}
Each entry reports mean accuracy in percent and average returned stopping depth in parentheses across $T_{\mathrm{test}}\in\{4,8,16,32,64\}$ (excluding the single crossing check and Jacobian cost). Depth-matched fixed depth interpolates fixed-depth accuracy at the exact average returned loop count of Label Sensitivity ($J_i(T)>2J_i(4)$). On fixed $T_{\mathrm{train}}=4$, per-prompt $J_i$ recovers 32.6--46.1 points relative to $T_{\mathrm{test}}=64$ while hidden-state step drift ($\tau_d=0.05$) almost never triggers and prediction stability loses another 13--28 points; predictive entropy ($\tau_H=0.6$) slightly beats $J_i$ on fixed $T_{\mathrm{train}}=4$ but degrades on $\mathrm{Unif}[1,16]$, whereas $J_i$ stays consistent across both regimes without threshold tuning.}
\label{tab:app-stopping}
\centering\footnotesize\setlength{\tabcolsep}{3.2pt}
\begin{tabular}{@{}llccccccc@{}}
\toprule
 & & Fixed & Fixed & Matched & Step & Pred. & Entropy & Label Sens.\\
Dataset & Model (flips) & $T{=}4$ & $T{=}64$ & Fixed & Drift & Stab. & $\tau{=}0.6$ & $2J(4)$\\
\midrule
CIFAR-100 & Fixed $T{=}4$ (25\%) & 70.7 (4.0) & 30.7 (64.0) & 37.6 (20.8) & 30.7 (64.0) & 50.1 (20.3) & 64.2 (16.3) & 63.3 (20.8)\\
CIFAR-100 & Fixed $T{=}4$ (0\%) & 82.3 (4.0) & 34.1 (64.0) & 40.8 (15.9) & 34.1 (64.0) & 51.4 (18.4) & 76.2 (12.2) & 71.4 (15.9)\\
CIFAR-100 & $\mathrm{Unif}[1,16]$ (25\%) & 64.8 (4.0) & 46.9 (64.0) & 63.2 (27.9) & 67.6 (8.6) & 67.1 (8.5) & 58.3 (28.8) & 64.1 (27.9)\\
CIFAR-100 & $\mathrm{Unif}[1,16]$ (0\%) & 80.7 (4.0) & 55.3 (64.0) & 77.3 (25.9) & 80.2 (8.2) & 80.3 (8.3) & 76.4 (21.3) & 79.0 (25.9)\\
\midrule
Fashion-MNIST & Fixed $T{=}4$ (25\%) & 81.4 (4.0) & 35.8 (64.0) & 40.0 (18.5) & 35.8 (63.9) & 52.0 (24.6) & 73.0 (18.1) & 69.8 (18.5)\\
Fashion-MNIST & Fixed $T{=}4$ (0\%) & 91.1 (4.0) & 36.7 (64.0) & 43.9 (11.1) & 36.7 (63.9) & 54.6 (25.6) & 86.3 (11.0) & 82.8 (11.1)\\
Fashion-MNIST & $\mathrm{Unif}[1,16]$ (25\%) & 77.0 (4.0) & 52.7 (64.0) & 76.1 (22.6) & 78.4 (8.4) & 77.9 (8.4) & 74.3 (19.1) & 75.3 (22.6)\\
Fashion-MNIST & $\mathrm{Unif}[1,16]$ (0\%) & 90.2 (4.0) & 63.4 (64.0) & 90.0 (17.0) & 90.5 (8.1) & 90.8 (8.1) & 86.1 (12.9) & 88.9 (17.0)\\
\bottomrule
\end{tabular}
\end{table}

\begin{table}[ht]
\caption{\textbf{Nested context-length sweep on \texttt{ByteDance/Ouro-1.4B} (Sec.~\ref{sec:real}, 200 paired episodes on 4-way AG News).}
Nested contexts $n\in\{12,24,48\}$, corresponding to 3, 6, and 12 shots per class under 0\% and 25\% label flips. Each example is capped at 140 characters so $n=48$ fits in 2,135 tokens, versus 180 characters in Table~\ref{tab:ouro}, which explains the slightly lower $n=24$ baseline. At $n=12$, accuracy stays near chance. Doubling $n=24$ to $48$ delays clean-label degradation through $T_{\mathrm{test}}=8$, whereas $T_{\mathrm{test}}=16$ still degrades even as 1-step drift drops to $0.043$ and $J_{\mathrm{logit}}$ rises $5.8\times$ clean and $18.9\times$ noisy.}
\label{tab:app-ouro-ctx}
\centering\small\setlength{\tabcolsep}{4.5pt}
\begin{tabular}{@{}lcccccc@{}}
\toprule
$n$ & $T_{\mathrm{test}}$ & Acc (0\%/25\%) & $\Delta$ vs.\ $T{=}4$ (0\%/25\%) & $P(\texttt{A--D})$ & Drift (0\%) & $J_{\mathrm{logit}}$ (0\%/25\%)\\
\midrule
12 & 4 & 36.5 / 32.0 & 0.0 / 0.0 & 0.981 & 0.169 & 0.439 / 0.492\\
12 & 8 & 34.0 / 28.5 & $-2.5$ / $-3.5$ & 0.966 & 0.069 & 0.273 / 0.327\\
12 & 16 & 31.0 / 25.5 & $-5.5$ / $-6.5$ & 0.886 & 0.045 & 0.418 / 0.538\\
\midrule
24 & 4 & \textbf{64.5 / 43.5} & 0.0 / 0.0 & 0.993 & 0.177 & 0.248 / 0.269\\
24 & 6 & 59.5 / 41.0 & $-5.0$ / $-2.5$ & 0.990 & --- & 0.160 / 0.170\\
24 & 8 & 59.5 / 40.5 & $-5.0$ / $-3.0$ & 0.989 & 0.070 & 0.164 / 0.135\\
24 & 12 & 58.5 / 38.5 & $-6.0$ / $-5.0$ & 0.961 & --- & 0.291 / 0.254\\
24 & 16 & 51.5 / 36.0 & $-13.0$ / $-7.5$ & 0.882 & 0.088 & \textbf{1.223 / 1.511}\\
\midrule
48 & 4 & 74.5 / \textbf{60.0} & 0.0 / 0.0 & 0.996 & 0.198 & 0.310 / 0.079\\
48 & 6 & \textbf{75.0} / 56.0 & $+0.5$ / $-4.0$ & 0.995 & --- & 0.300 / 0.063\\
48 & 8 & 74.5 / 55.0 & $0.0$ / $-5.0$ & 0.994 & 0.079 & 0.302 / 0.072\\
48 & 12 & 68.0 / 45.0 & $-6.5$ / $-15.0$ & 0.953 & --- & 0.790 / 0.287\\
48 & 16 & 60.0 / 43.0 & $-14.5$ / $-17.0$ & 0.768 & \textbf{0.043} & \textbf{1.787 / 1.490}\\
\bottomrule
\end{tabular}
\end{table}

\FloatBarrier
\section{Non-Gaussian Feature Regression on Digits}
\label{app:digits}

To check that our regression findings are not specific to Gaussian covariates, we sample context covariates $x_i$ from the 64-dimensional UCI Digits image dataset, with $N=1{,}797$, empirical power-law exponent $\hat\alpha=1.57$, raw $R_{10}=21.4$, and top-10 excess kurtosis $-0.11$, and draw synthetic linear targets $y=X\beta+\varepsilon$ at $\sigma=0.5$.
Table~\ref{tab:app-digits} shows the same depth separation for both full-matrix linear attention and Input-Injected Post-Norm softmax Transformers. Short-loop models at $T_{\mathrm{train}}\in\{2,4\}$ degrade strongly by $T_{\mathrm{test}}=64$, including under noiseless labels for softmax $T_{\mathrm{train}}=2$. Deeper models at $T_{\mathrm{train}}\in\{8,16\}$ and randomized-depth models curb this degradation, remaining flat in softmax and $T_{\mathrm{train}}=16$ linear attention, while achieving lower long-context risk.

\begin{table}[ht]
\caption{\textbf{Non-Gaussian Digits image-feature regression (3 seeds).} Mean test MSE at $T_{\mathrm{test}}=4$ and $T_{\mathrm{test}}=64$ under noisy ($\sigma=0.5$) and noiseless ($\sigma=0$) context labels, plus long-context best-depth risk ($n_{\mathrm{test}}=80$ for linear attention; $n_{\mathrm{test}}=60$ for softmax).}
\label{tab:app-digits}
\centering\small\setlength{\tabcolsep}{4.5pt}
\begin{tabular}{@{}llcccc@{}}
\toprule
Model Family & Training Regime & Noisy ($T=4$) & Noisy ($T=64$) & Noiseless ($T=64$) & Long-Context\\
\midrule
Linear Attention & Fixed $T=2$ & 0.536 & 0.824 & 0.467 & 0.249\\
Linear Attention & Fixed $T=4$ & 0.517 & 0.805 & 0.437 & 0.224\\
Linear Attention & Fixed $T=8$ & 0.535 & 0.693 & 0.388 & 0.213\\
Linear Attention & Fixed $T=16$ & 0.604 & 0.581 & 0.352 & 0.204\\
Linear Attention & Randomized $\mathrm{Unif}[1,16]$ & 0.517 & 0.712 & 0.375 & 0.207\\
Linear Attention & Unlooped $L=4$ & 0.516 & --- & --- & 0.340\\
\midrule
Softmax (Post-Norm) & Noiseless $T=2$ & 1.053 & 5.101 & 5.074 & 0.303\\
Softmax (Post-Norm) & Noiseless $T=4$ & 0.511 & 1.444 & 1.359 & 0.254\\
Softmax (Post-Norm) & Noiseless $T=8$ & 0.513 & 0.506 & 0.368 & 0.237\\
Softmax (Post-Norm) & Noiseless $\mathrm{Unif}[1,16]$ & 0.514 & 0.508 & 0.373 & 0.235\\
Softmax (Post-Norm) & Noisy $T=4$ & 0.510 & 0.548 & 0.435 & 0.348\\
Softmax (Post-Norm) & Noisy $\mathrm{Unif}[1,16]$ & 0.503 & 0.500 & 0.424 & 0.347\\
\bottomrule
\end{tabular}
\end{table}

\FloatBarrier
\section{Softmax Ablation with Untied Input and Output Blocks}
\label{app:ablation}

To verify that statistical overthinking in Sec.~\ref{sec:softmax} is not specific to a single-block recurrence, we evaluate a recurrent-depth architecture with untied input and output blocks \citep{geiping2025scaling} on the same nonlinear softmax regression benchmark at $d=64$, $\alpha=1.5$, and $n_{\mathrm{train}}=20$.
Each model stacks one untied input Transformer block, one weight-tied Input-Injected Post-Norm recurrent core block, and one untied output block across 9 pretraining configurations.
Table~\ref{tab:app-ece} shows the same qualitative boundary.
Short noiseless training at $T_{\mathrm{train}}\in\{2,3,4\}$ degrades both noiseless and noisy test MSE by $T_{\mathrm{test}}=64$ while driving Label Sensitivity $J(T_{\mathrm{test}})$ upward.
Deeper training at $T_{\mathrm{train}}=8$ and randomized depth $\mathrm{Unif}[1,16]$ stay flat.
Noisy pretraining substantially dampens both effects, leaving only mild residual drift at $T_{\mathrm{train}}\in\{3,4\}$ that $\mathrm{Unif}[1,16]$ removes.

\begin{table}[ht]
\caption{\textbf{Softmax ablation with untied input and output blocks (9 configurations, 3 seeds).} Test MSE and Label Sensitivity $J$ at reference depth $T_{\mathrm{ref}}\in\{2,3,4,8\}$ versus $T_{\mathrm{test}}=64$, plus long-context best-depth risk ($n_{\mathrm{test}}=60$).}
\label{tab:app-ece}
\centering\small
\begin{tabular}{@{}lcccccc@{}}
\toprule
Pretraining Regime & $T_{\mathrm{ref}}$ & Noiseless ($T_{\mathrm{ref}}\to 64$) & Noisy ($T_{\mathrm{ref}}\to 64$) & $J(T_{\mathrm{ref}})\to J(64)$ & $n_{\mathrm{test}}=60$ Best-Depth\\
\midrule
Noiseless, $T_{\mathrm{train}}=2$ & 2 & $0.289\to 0.314$ & $0.352\to 0.391$ & $0.298\to 0.432$ & 0.198\\
Noiseless, $T_{\mathrm{train}}=3$ & 3 & $0.287\to 0.373$ & $0.353\to 0.460$ & $0.292\to 0.523$ & 0.194\\
Noiseless, $T_{\mathrm{train}}=4$ & 4 & $0.295\to 0.332$ & $0.356\to 0.412$ & $0.288\to 0.415$ & 0.201\\
Noiseless, $T_{\mathrm{train}}=8$ & 8 & $0.286\to 0.286$ & $0.348\to 0.349$ & $0.294\to 0.298$ & 0.194\\
Noiseless, Unif[1,16] & 4 & $0.282\to 0.282$ & $0.347\to 0.346$ & $0.299\to 0.297$ & 0.191\\
\midrule
Noisy, $T_{\mathrm{train}}=2$ & 2 & $0.308\to 0.308$ & $0.350\to 0.354$ & $0.197\to 0.219$ & 0.235\\
Noisy, $T_{\mathrm{train}}=3$ & 3 & $0.308\to 0.312$ & $0.350\to 0.370$ & $0.197\to 0.265$ & 0.231\\
Noisy, $T_{\mathrm{train}}=4$ & 4 & $0.309\to 0.313$ & $0.350\to 0.374$ & $0.199\to 0.272$ & 0.229\\
Noisy, Unif[1,16] & 4 & $0.308\to 0.308$ & $0.350\to 0.350$ & $0.194\to 0.193$ & 0.238\\
\bottomrule
\end{tabular}
\end{table}

\end{document}